\documentclass[10pt,twocolumn,letterpaper]{article}

\usepackage[pagenumbers]{cvpr}

\usepackage{marvosym}

\usepackage{xspace}
\usepackage{booktabs}
\usepackage{multirow}
\usepackage{cuted}
\usepackage{capt-of}
\usepackage{colortbl}
\usepackage{tabularx}
\definecolor{oursrow}{gray}{0.93}
\usepackage{placeins}

\usepackage{algorithm}
\usepackage{algpseudocode}

\newcommand{\method}{Sisyphus\xspace}
\newcommand{\vla}{Outis-VLA\xspace}
\newcommand{\metric}{TTR\xspace}

\usepackage{tikz}
\usetikzlibrary{positioning,arrows.meta,fit,calc,backgrounds,decorations.pathreplacing,shapes.geometric}

\definecolor{bpOurs}{RGB}{0,114,178}
\definecolor{bpPrior}{RGB}{213,94,0}
\definecolor{bpData}{RGB}{0,158,115}
\definecolor{bpAccent}{RGB}{230,159,0}
\definecolor{bpGray}{RGB}{110,110,110}
\definecolor{bpLight}{RGB}{238,238,238}
\colorlet{bpOursFill}{bpOurs!18}
\colorlet{bpPriorFill}{bpPrior!15}
\colorlet{bpDataFill}{bpData!15}

\tikzset{
  bp/base/.style   ={draw=black!70, line width=0.5pt, rounded corners=2pt, align=center,
                     font=\sffamily\scriptsize, minimum height=0.6cm, inner sep=3pt},
  bp/module/.style ={bp/base, fill=white},
  bp/frozen/.style ={bp/base, fill=bpLight, draw=bpGray, text=black!80},
  bp/ours/.style   ={bp/base, fill=bpOursFill, draw=bpOurs, line width=0.7pt},
  bp/prior/.style  ={bp/base, fill=bpPriorFill, draw=bpPrior},
  bp/data/.style   ={bp/base, fill=bpDataFill, draw=bpData},
  bp/todo/.style   ={bp/base, dashed, draw=bpGray, text=bpGray},
  bp/flow/.style   ={-{Latex[length=1.6mm]}, line width=0.6pt, black!75},
  bp/note/.style   ={font=\sffamily\tiny, text=bpGray, align=center},
  bp/panel/.style  ={font=\sffamily\footnotesize\bfseries, anchor=west},
  bp/frame/.style  ={draw=black!70, fill=white, line width=0.4pt},
}

\definecolor{cvprblue}{rgb}{0.21,0.49,0.74}
\usepackage[pagebackref,breaklinks,colorlinks,allcolors=cvprblue]{hyperref}

\def\confName{CVPR}
\def\confYear{2027}

\title{Sisyphus Never Stops: Task-Agnostic Object Reset Toward Unattended Real-Robot Manipulation}

\author{
Jiahui Zhao$^{1,*}$ \quad Yueyao Si$^{1,*}$ \quad Yeying Jin$^{1,*}$ \quad Mengxuan Tian$^{1}$ \quad Haoran Chen$^{2}$ \\
Jingxiang Guo$^{1}$ \quad Ziyi Ye$^{3}$ \quad Haoyu Zhao$^{1,\dagger,\text{\Letter}}$ \quad Shuicheng Yan$^{1}$ \\[6pt]
{\normalsize $^{1}$National University of Singapore \quad $^{2}$University of Maryland \quad $^{3}$Fudan University} \\[6pt]
{\footnotesize $^{*}$\,Equal contribution \qquad $^{\dagger}$\,Project lead \qquad $^{\text{\Letter}}$\,Corresponding author}
}

\begin{document}
\maketitle
\begin{strip}
\centering
\includegraphics[width=\textwidth]{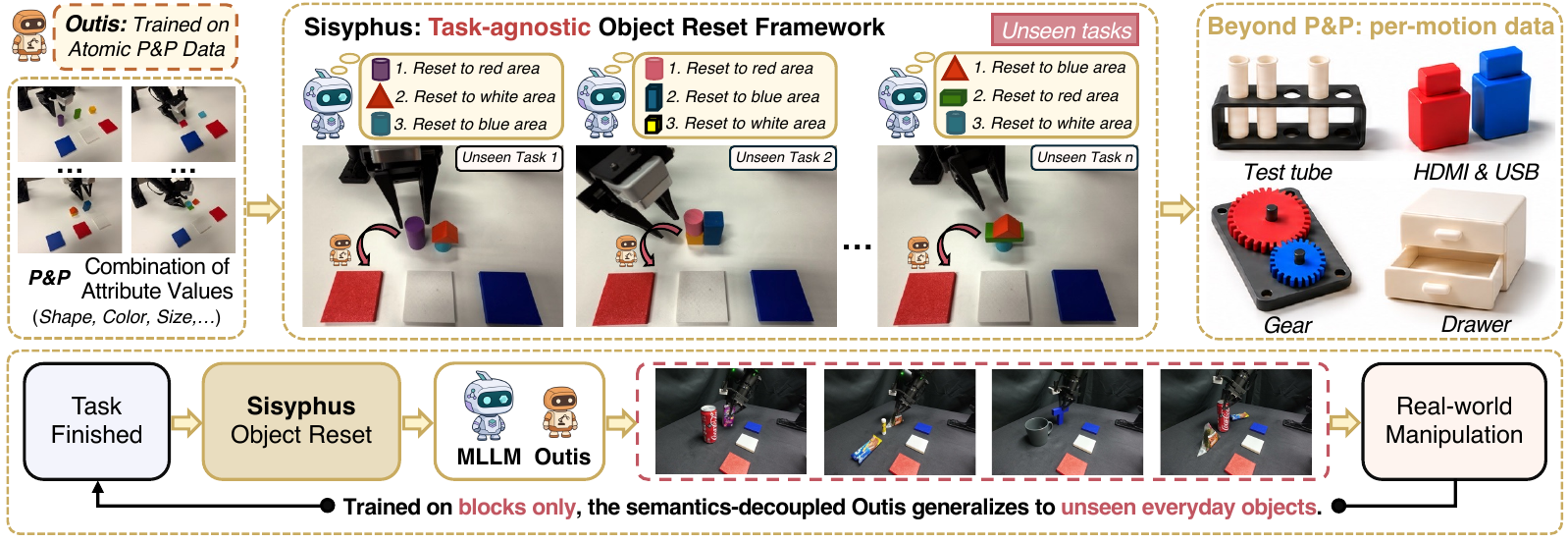}
\captionof{figure}{\textbf{Task-agnostic object reset with \method.}
\textit{Top left:} \vla is trained once on atomic pick-and-place (P\&P) demonstrations with blocks, which cover combinations of attribute values. \textit{Top middle:} for an unseen task, the MLLM plans which object returns to which region and names each object by its attributes, so the task needs no task-specific demonstrations. \textit{Top right:} motions beyond P\&P, such as extraction from a fixture, use per-motion data. \textit{Bottom:} \method resets the scene after each trial so that the next one can begin; trained on blocks only, the semantics-decoupled \vla generalizes to unseen everyday objects such as cans and packaged snacks.}
\end{strip}
\begin{abstract}
Scaling real-world robot manipulation is limited by manual resets: between trials, a human must return every manipulated object to its place.
We present Sisyphus, a task-agnostic object reset framework for physical robots.
Our key observation is that reset takes only a few types of motion, dominated by pick-and-place (P\&P), and that within a motion type an object's category identifies which object to move but not how to move it.
A multimodal large language model (MLLM) therefore selects and grounds each object and describes it by visual attributes instead of its name, and Outis-VLA, a semantics-decoupled vision-language-action policy, executes these attribute instructions.
P\&P is learned once from block demonstrations and transfers to unseen everyday objects, so a new P\&P reset in the same workspace needs no task-specific demonstrations; extraction from a fixture is learned on one object and applied to others.
A training-free initial-noise search and a hierarchical closed-loop reset then reduce and recover from failed attempts.
We also build Sisyphus-Bench, a real-robot benchmark, and propose Tries-to-Reset (TTR), the mean number of attempts per object, in which a reset that needs a human is charged the maximum.
On five block scenes, Sisyphus needs 1.29 attempts per object against 2.95 for the strongest baseline, extracts two objects that Outis-VLA has never extracted with a TTR of 1.16 and 1.00, and completes 80\% of the resets with unseen everyday objects on the first pass.
Project page: \href{ https://zhaooo1166.github.io/Sisyphus/}{ https://zhaooo1166.github.io/Sisyphus/}.
\end{abstract}

\section{Introduction}
\label{sec:intro}

\begin{flushright}
\small\itshape
One must imagine Sisyphus happy.\\
\upshape --- Albert Camus, \textit{The Myth of Sisyphus}
\end{flushright}

\noindent Every real-world manipulation trial leaves objects out of place, and they must be put back before the next trial can begin.
After a policy stacks blocks or inserts a test tube into a rack, a human operator returns each object to its designated place by hand.
This object reset remains a major bottleneck for real-world robot learning.
Evaluating a single policy over a hundred trials requires a hundred manual resets, and collecting data at scale multiplies this cost across every scene and task.
Sisyphus had gravity to roll his boulder down the hill for free; in the laboratory, a human must carry it, and no experiment can run faster than that human.

Recent methods have begun to remove the human from this loop, but each pays for it either in task-specific data or in reliability.
One group learns the reset from data of the task at hand.
Reset-free reinforcement learning trains a backward policy that undoes the forward task~\cite{eysenbach2018leave,sharma2022state}, and AutoEval~\cite{zhou2025autoeval} fine-tunes a generalist policy on about a hundred demonstrations per scene.
HALTER~\cite{jiang2026rollout} sequences atomic vision-language-action (VLA) skills with a large language model (LLM), yet each skill still requires 30--50 demonstrations and each task hand-written reference cases.
The other group avoids task-specific data: agent harnesses~\cite{wang2026auriga} let a multimodal large language model (MLLM) steer a frozen VLA or write motion code.
Their execution is slower and less reliable, because the generated code waits on model inference~\cite{chen2026amp} and the VLA is only weakly conditioned on open-vocabulary instructions~\cite{zhang2026harnessvla}.
To our knowledge, no method resets a new task both without task-specific data and with reliable execution on a real robot.

Our key observation is that object reset is more structured than the tasks that precede it.
A trial changes the scene through the objects it moves, so undoing it takes only a few types of motion, dominated by \textit{pick-and-place (P\&P)}.
In Table~\ref{tab:coverage}, P\&P alone suffices to reset 78\% of the 150 tasks in the public benchmarks RoboTwin~2.0, RoboDojo and LIBERO, and adding extraction from a fixture raises this share to 85\%.
Within a motion type, the object category mainly identifies \emph{which} object to move, while \emph{how} to move it depends on the object's location and coarse geometry, both of which the policy perceives from its observations.
Current VLAs~\cite{brohan2023rt,kim2024openvla,intelligence2025pi}, however, ground the object and generate its trajectory from the same open-vocabulary instruction, so an unseen object name is out of distribution even when the motion it requires is familiar to the policy.

\begin{table}[t]
\centering
\caption{\textbf{Motion types needed to reset public benchmarks.} Share (\%) of tasks by the hardest motion type that their reset needs, derived from each task's initialization and success status. P\&P: pick-and-place; Extr.: extraction from a fixture; Artic.: articulated objects; Ins.: precise insertion; Def.: deformable objects; Irr.: irreversible changes; None: tasks that need no reset.
}
\label{tab:coverage}
\small
\setlength{\tabcolsep}{2.6pt}
\resizebox{\columnwidth}{!}{%
\begin{tabular}{lc| cccccc c}
\toprule
Benchmark & Tasks & P\&P & Extr. & Artic. & Ins. & Def. & Irr. & None \\
\midrule
RoboTwin 2.0~\cite{chen2025robotwin2} & 50/50 & 86.0 & 0.0 & 8.0 & 0.0 & 0.0 & 0.0 & 6.0 \\
RoboDojo~\cite{chen2026robodojo} & 60/60 & 66.7 & 16.7 & 5.0 & 3.3 & 1.7 & 3.3 & 3.3 \\
LIBERO~\cite{liu2023libero} & 40/40 & 85.0 & 0.0 & 15.0 & 0.0 & 0.0 & 0.0 & 0.0 \\
\midrule
All & 150/150 & \textbf{78.0} & 6.7 & 8.7 & 1.3 & 0.7 & 1.3 & 3.3 \\
\bottomrule
\end{tabular}%
}
\end{table}

In this paper, we present \textbf{\method}, a task-agnostic object reset framework that separates these two roles: an MLLM decides \emph{which} object to move and \emph{where}, and \textbf{\vla}, a semantics-decoupled VLA, decides \emph{how}.
At each step, the MLLM selects an object that is not yet in place, grounds it with its target region, and describes it by a few visual attributes instead of its name, as in ``\textit{pick up the purple cylinder on the left and place it at the center of the white region}''.
\vla is post-trained from $\pi_{0.5}$~\cite{intelligence2025pi} on instructions of this form, so its flow-matching action expert conditions on attributes rather than category words.
An unseen object then reaches the policy as a new combination of attribute values it has already grounded, which turns open-vocabulary grounding into compositional generalization over a small, closed input space.
Objects are never named, and only the words that specify a motion and its fixture are kept, as in ``\textit{take the blue object out of the black hub}''.
With object names removed, what \vla has to learn is an object-agnostic motion, so \method collects its data per motion type rather than per scene~\cite{zhou2025autoeval} or per skill~\cite{jiang2026rollout}.
Extraction from a fixture is learned from demonstrations on one object and applied to other objects.
P\&P is learned once from task-agnostic block demonstrations and transfers to unseen everyday objects, so that a new P\&P reset in the same workspace requires neither task-specific demonstrations nor any further training of the policy.

However, generalization alone does not complete a reset: a sampled action chunk may miss its target, and a failed attempt must be detected before it can be retried.
We therefore add two components.
A training-free \emph{initial-noise search} samples several initial noises of the flow-matching policy and executes the chunk whose planned endpoint is closest to the target grounded by the MLLM.
A \emph{hierarchical closed-loop reset} monitors each grasp from proprioception, verifies each attempt with the MLLM, and repairs objects displaced by later steps from a scene memory.

Object reset also lacks a public benchmark and a suitable metric.
We build \textbf{Sisyphus-Bench}, a real-robot benchmark with five block scenes and two extraction cases.
A single success rate cannot describe a reset that is retried: it shows neither how many tries it took nor whether a human had to finish it.
We instead report \textbf{Tries-to-Reset (TTR)}, the mean number of attempts per object, where a reset that needs a human is charged the maximum. Our contributions are:

\begin{figure*}[t!]
\centering
\includegraphics[width=\linewidth]{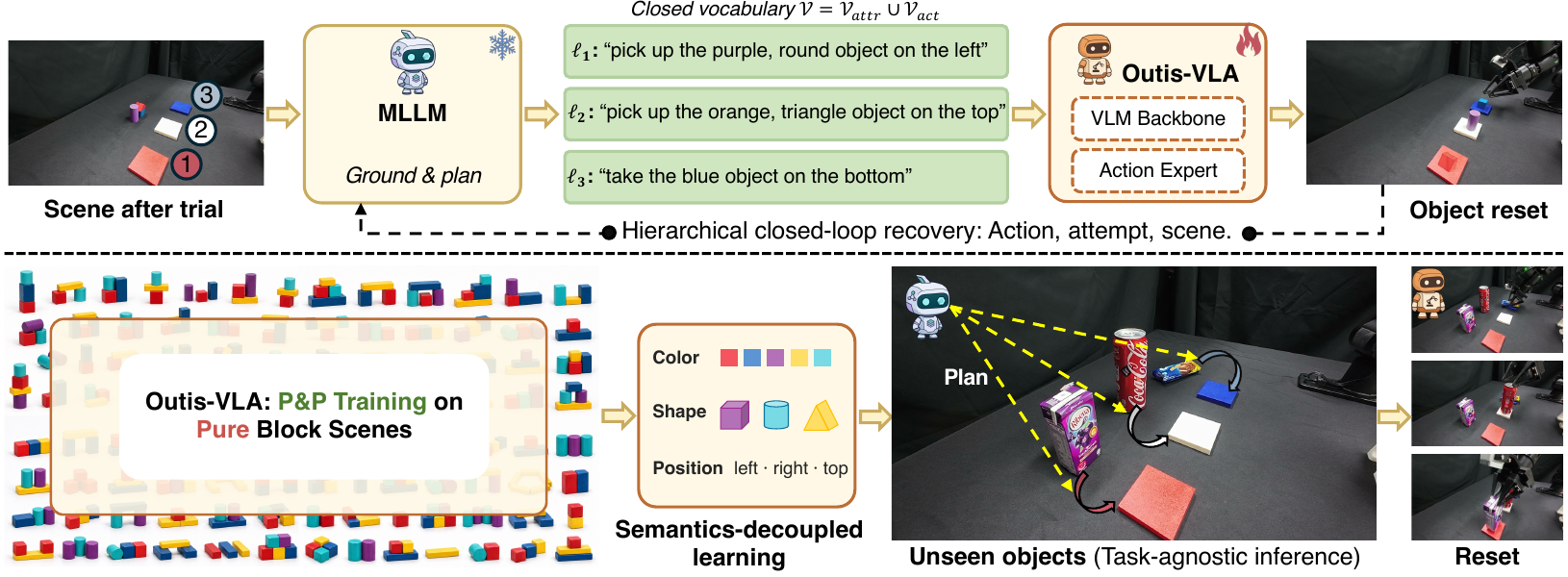}
\caption{\textbf{Overview of \method.}
\textit{Top:} given the scene after a trial, the frozen MLLM grounds each object and region and plans the reset as instructions $\ell_1, \ell_2, \ell_3$ in the closed vocabulary $\mathcal{V} = \mathcal{V}_{\text{attr}} \cup \mathcal{V}_{\text{act}}$. \vla executes them one at a time, and a hierarchical closed loop retries or repairs at the action, attempt and scene levels.
\textit{Bottom:} \vla learns P\&P from block scenes only, with objects described by color, shape and position instead of category words, and then resets unseen everyday objects with no further training.}
\label{fig:overview}
\end{figure*}

\begin{itemize}
    \item We propose \method, a task-agnostic object reset framework organized by motion type, in which an MLLM decides which object to move and where, a VLA decides how, and a closed loop recovers from failures.
    \item We introduce \vla, a semantics-decoupled VLA that receives objects as visual attributes rather than category words. Its P\&P, learned from block demonstrations, transfers to unseen everyday objects, so a new P\&P reset in the same workspace requires no task-specific demonstrations. A training-free initial-noise search steers its samples toward the target grounded by the MLLM.
    \item We build Sisyphus-Bench, a real-robot benchmark for object reset, and propose \metric, a metric for reset under retries. \method reaches a \metric of 1.29 on five held-out block scenes, against 2.95 for the strongest baseline, and of 1.16 and 1.00 on a USB stick and a test tube, two objects it has never extracted in training.
\end{itemize}

\section{Related Work}
\label{sec:related}

\paragraph{Autonomous reset.}
Real-robot evaluation needs many trials from controlled initial conditions~\cite{kressgazit2024robot}; simulated proxies~\cite{li2024simpler} and distributed evaluation~\cite{atreya2025roboarena} reduce this cost but not the physical reset.
Reset hardware returns doors, drawers or objects to their start~\cite{dufrene2024door,zhou2025autoeval}, and reset-free RL learns a backward policy alongside the forward one~\cite{eysenbach2018leave,zhu2020ingredients,gupta2021reset,sharma2021autonomous,sharma2022autonomous,sharma2022state,walke2022dont,zhao2026lstd,yang2024robofume}, but both are tied to the task they undo.
AutoEval~\cite{zhou2025autoeval} trains a reset policy on about a hundred demonstrations per scene, and HALTER~\cite{jiang2026rollout} sequences atomic VLA skills with an LLM planner, with 30--50 demonstrations per skill and reference cases per task.
Failure recovery instead acts within a trial: failures detected by language-model reasoning~\cite{liu2023reflect,duan2024aha}, VLM success detection~\cite{du2023vision,wang2026chinese}, constraint monitoring~\cite{zhou2025code} or sample consistency~\cite{agia2024sentinel} are undone by recovery policies~\cite{dai2024racer} or object-centric reset skills~\cite{zhao2026flare} so the current task can proceed.
Object reset runs after every trial to restore the start of the next, and \method reuses such detection for verification.

\paragraph{VLA policies.}
VLAs~\cite{brohan2022rt1,brohan2023rt,kim2024openvla,team2024octo,black2024pi0,intelligence2025pi} trained on large robot datasets~\cite{oneill2024open,khazatsky2024droid}, with diffusion or flow-matching action experts~\cite{chi2023diffusion,lipman2023flow}, identify the object and generate the motion from one open-vocabulary instruction.
Prior work moves grounding into a separate interface: spatial features~\cite{shridhar2022cliport}, multimodal prompts~\cite{jiang2023vima}, detected object locations~\cite{stone2023moo}, trajectory sketches~\cite{gu2024rttrajectory,li2025hamster} or language motions~\cite{belkhale2024rth}.
\vla keeps the interface in language over a closed attribute vocabulary, so it keeps the inputs of $\pi_{0.5}$ and may retain a word that specifies the motion.
At inference, a VLA can be improved without retraining by re-ranking its samples with a value function~\cite{nakamoto2024steering}, a VLM verifier~\cite{kwok2025robomonkey} or temporal coherence~\cite{liu2025bid}, or by steering its sampler with latent-noise RL~\cite{wagenmaker2025dsrl} or reward gradients~\cite{liu2026vls}; image generators also search initial noises~\cite{ma2025inference}.
Our noise search needs no verifier or training: it scores each chunk by the distance from its planned endpoint to the MLLM-grounded target.

\paragraph{Planners and agent harnesses.}
Language models sequence skills~\cite{ahn2022saycan,huang2022inner}, write policy code~\cite{liang2023code,zhao2026maliang}, or output constraints and points for a motion planner~\cite{huang2023voxposer,huang2024rekep,liu2024moka,nasiriany2024pivot}.
Recent harnesses let an MLLM drive the robot zero-shot through code~\cite{wang2026auriga,chen2026amp}, discrete action units~\cite{chen2026showharness} or a frozen VLA~\cite{zhang2026harnessvla}, at the cost of speed~\cite{chen2026amp} or with instructions the VLA only weakly follows~\cite{zhang2026harnessvla}.
\method instead trains the policy on the vocabulary in which the MLLM instructs it.

\section{\method Framework}
\label{sec:method}

Given the scene after a trial and a text list of its objects and target regions, \method puts every object into a region of its own on a physical robot, as shown in Fig.~\ref{fig:overview}.
\cref{sec:outis} describes how an MLLM decides which object to move and where and how \vla moves it, and \cref{sec:recovery} the hierarchical closed loop that detects failed attempts at three levels and retries them from the current scene each time.

\subsection{Problem Formulation}
\label{sec:problem}

A scene contains $K$ objects $\{o_1, \dots, o_K\}$ and $K$ target regions on the table with centers $\{\mathbf{c}_1, \dots, \mathbf{c}_K\}$, both given only as named lists in text rules (\eg, \textit{red cube}, \textit{blue region}).
With $\mathbf{x}_k$ the position of $o_k$ in the table plane, the scene state $s = (\mathbf{x}_1, \dots, \mathbf{x}_K)$ is valid when every object rests, within a tolerance $\tau$, in a region of its own,
\begin{equation}
    \rho(s) = \max_{\phi} \textstyle\prod_{k} \mathbf{1}\big[ \| \mathbf{x}_k - \mathbf{c}_{\phi(k)} \|_2 \leq \tau \,\wedge\, \text{rest}(o_k) \big],
    \label{eq:restored}
\end{equation}
where $\phi$ ranges over one-to-one assignments of objects to regions and $\text{rest}(o_k)$ indicates that $o_k$ is at rest on the table.
The assignment is not fixed in advance and only position is checked, because a pick-and-place returns an object to a place rather than to an exact pose.
The same criterion covers extraction: the object is taken out of its fixture and placed in a preset target region, where the next trial then starts.

Starting from the state $s^{(0)}$ left by the trial, the robot places one object per \emph{step}, and each step takes one or more \emph{attempts}, after each of which the arm returns to its home pose.
With $s^{(n)}$ the state after attempt $n$, object reset is to find a controller $\mu$ that reaches a valid state in as few attempts as possible and without a human,
\begin{equation}
    \min_{\mu} \; \mathbb{E}\big[n^\star\big], \qquad n^\star = \min \big\{ n \geq 1 : \rho\big(s^{(n)}\big) = 1 \big\}.
    \label{eq:nstar}
\end{equation}
The controller never observes $s$.
It receives $O_t = (I_t, D_t, I^{\text{w}}_t, \mathbf{q}_t)$, an RGB image and a metric depth map from a fixed, calibrated camera, a wrist image and proprioception, and commands $\mathbf{a}_t = (\Delta\mathbf{p}_t, \Delta\mathbf{r}_t, g_t)$, a translation and a rotation of the end effector and the gripper state.

\subsection{Semantics-Decoupled Execution}
\label{sec:outis}

A VLA that receives ``\textit{put the apple back}'' must ground ``apple'' in the observation before it can move, and this grounding fails for categories that its robot data do not cover.
\method therefore moves grounding out of the policy: the MLLM decides which object to move and where to put it, and the policy only has to decide how to move it there.

\paragraph{Object selection and grounding.}
\label{sec:translation}
At each step $m$, the MLLM selects an object that is not yet placed and a free region, and grounds each of them as a pixel:
\begin{equation}
\begin{aligned}
    (o_m, R_m) &= \textrm{MLLM}_{\text{sel}}\big(\mathcal{L}, \mathcal{H}_{m-1}, I_t\big), \quad o_m \notin \mathcal{P}_{m-1},\\
    \mathbf{u} &=
    \begin{cases}
        \mathbf{u}^{1}, & \|\mathbf{u}^{1} - \mathbf{u}^{0}\|_2 \leq \delta_{\text{px}},\\
        \mathbf{u}^{0}, & \text{otherwise}.
    \end{cases}
\end{aligned}
\label{eq:ground}
\end{equation}
Here $\mathcal{L}$ is the object and region lists, $\mathcal{H}_{m-1}$ the previous outcomes, $\mathcal{P}_{m-1}$ the placed objects, and $\mathbf{u}^{0}$ the pixel the MLLM returns on $I_t$.
Since this pixel is often slightly off for small objects, the MLLM answers again on an upsampled crop around $\mathbf{u}^{0}$, which gives $\mathbf{u}^{1}$; a shift larger than $\delta_{\text{px}}$ means that it has moved to a different object, so the coarse pixel is kept.
The pixel is then lifted to the world frame with the calibrated camera model and the depth map $D_t$,
\begin{equation}
    \mathbf{x} = \operatorname{median}_{\mathbf{u}' \in \mathcal{W}(\mathbf{u})} \; \Pi^{-1}\big(\mathbf{u}', D(\mathbf{u}')\big),
    \label{eq:lift}
\end{equation}
where $\Pi^{-1}$ back-projects a pixel at its depth and the median over a small window $\mathcal{W}(\mathbf{u})$ suppresses depth noise at object edges.
This yields the object point $\mathbf{x}_{o}$ and the region center $\mathbf{c}$.
The MLLM also enumerates every object on the table, and lifting these pixels gives the point set $\mathcal{X}_t$ that \cref{sec:recovery} uses to tell the target apart from its neighboring objects.

The MLLM then refers to the object without naming it.
Each instruction follows the template ``\textit{pick up the $\langle$color$\rangle$ $\langle$shape$\rangle$ $\langle$position$\rangle$ and place it at the center of the $\langle$color$\rangle$ region}'', so that the object is identified by attribute values from a small vocabulary $\mathcal{V}_{\text{attr}}$ rather than by a category word.
Color and shape identify most objects, and the position phrase, such as \textit{on the left}, separates those that share both.
These attributes only have to single out one object in the scene, not to describe it: its size, pose and material are left to what the policy sees.
The remaining words, collected in $\mathcal{V}_{\text{act}}$, specify the motion and the fixture it acts on, such as \textit{take \dots\ out of} and \textit{hub}: the instruction for the USB task thus reads ``\textit{take the blue object out of the black hub}''.

\paragraph{Attribute-conditioned policy.}
\vla builds on $\pi_{0.5}$~\cite{intelligence2025pi}, whose action expert generates actions by flow matching.
It receives the two camera images and the proprioceptive state of $O_t$ together with the instruction $\ell$, and maps an initial noise to an action chunk:
\begin{equation}
    \mathbf{A}_t = \Phi_\theta\big(\boldsymbol{\epsilon};\, O_t, \ell\big), \qquad \boldsymbol{\epsilon} \sim \mathcal{N}(\mathbf{0}, \mathbf{I}),
    \label{eq:policy}
\end{equation}
where $\Phi_\theta$ integrates the learned velocity field with a fixed number of Euler steps and $\mathbf{A}_t = (\mathbf{a}_{t,1}, \dots, \mathbf{a}_{t,H})$.
\vla keeps the architecture and action space of $\pi_{0.5}$ and is post-trained on instructions written only in the closed vocabulary $\mathcal{V} = \mathcal{V}_{\text{attr}} \cup \mathcal{V}_{\text{act}}$, with the data described in \cref{sec:exp_setup}.
A conventional VLA must associate every category word with an appearance, so an unseen category leaves it without a grounding.
\vla instead receives an unseen object as a new combination of attribute values it has already grounded, which turns open-vocabulary grounding into compositional generalization over a small, closed input space; Table~\ref{tab:everyday} evaluates this on unseen everyday objects.

With object names removed, what remains to be learned is a motion, so data are collected per motion type.
We instantiate two: P\&P, learned from block demonstrations, and extraction from a fixture, learned from demonstrations on an HDMI connector.
A further motion type adds its verbs to $\mathcal{V}_{\text{act}}$ and its demonstrations to the data, while the MLLM, the search and the closed loop below stay unchanged.

\paragraph{Initial-noise search.}
\label{sec:bon}
A single sample of \cref{eq:policy} can still head for a neighbor of the same color or stop short of the region, while another draw from the same distribution heads for the right object.
We therefore draw several samples and execute the one that heads for the target located by the MLLM, a Best-of-$N$ search (BoN-$N$) over initial noises.
At each query, we draw $N$ noises $\boldsymbol{\epsilon}_i = \sigma \mathbf{z}_i$ with $\mathbf{z}_i \sim \mathcal{N}(\mathbf{0}, \mathbf{I})$ and denoise them with the same frozen policy and observation, which gives candidate chunks $\mathbf{A}^{(i)}$.
We integrate the translations of each candidate from the current end-effector position $\mathbf{p}_t$ and execute the one whose planned endpoint is closest to the target $\mathbf{g}$ in the table plane,
\begin{align}
    \hat{\mathbf{p}}^{(i)} &= \mathbf{p}_t + \mathbf{s} \odot \textstyle\sum_{j=1}^{H} \Delta\mathbf{p}^{(i)}_{t,j}, \label{eq:endpoint}\\
    i^\star &= \arg\min_{i} \big\| \hat{\mathbf{p}}^{(i)}_{xy} - \mathbf{g}_{xy} \big\|_2, \label{eq:bon}
\end{align}
where $\mathbf{s}$ converts normalized actions into meters and is fitted once on demonstrations, and $\mathbf{g} = \mathbf{x}_o$ before the grasp and $\mathbf{g} = \mathbf{c}$ while the object is held.
The search is switched off once the end effector is within $d_{\text{near}}$ of $\mathbf{g}$, and after a grasp it resumes only when the gripper has risen by $\Delta z$.
The final approach, the grasp and the release are thus left to the policy's own samples, while the search acts on the long transport motions where a wrong direction is costly.
Every executed chunk is a sample of \vla itself: unlike reward-guided sampling~\cite{liu2026vls}, which adds reward gradients to the denoising steps, the search needs neither a reward model nor fine-tuning and never moves an action away from the learned distribution.
The scale $\sigma$ sets the spread of the candidates, and $N = 1$ with $\sigma = 1$ is the plain policy.

\subsection{Hierarchical Closed-Loop Reset}
\label{sec:recovery}

\begin{algorithm}[t]
\caption{Hierarchical closed-loop reset}
\label{alg:reset}
\small
\begin{algorithmic}[1]
\Require object and region lists $\mathcal{L}$
\State $\mathcal{P} \gets \emptyset$, \; $\mathcal{H} \gets \emptyset$
\While{some object is not in $\mathcal{P}$}
  \State $(o_m, R_m) \gets \textrm{MLLM}_{\text{sel}}(\mathcal{L}, \mathcal{H}, I_t)$ \Comment{(\ref{eq:ground})}
  \State ground the region center $\mathbf{c}$ \Comment{(\ref{eq:lift})}
  \Repeat \Comment{one attempt}
    \State ground $\mathbf{x}_o$, enumerate $\mathcal{X}_t$ \Comment{(\ref{eq:lift})}
    \State \textbf{if} $\mathbf{x}_o$ is near $\mathcal{P}$ \textbf{then} reselect via $\mathcal{M}$ \Comment{scene}
    \Repeat
      \State execute a BoN-$N$ chunk \Comment{(\ref{eq:endpoint}), (\ref{eq:bon})}
      \State update the holding state $h$ \Comment{(\ref{eq:hold})}
      \State \textbf{if} wrong grasp \textbf{then} abort \Comment{action}
    \Until{released after holding, or aborted}
    \State open the gripper and return to the home pose
    \For{each $o_j \in \mathcal{P}$} \Comment{scene}
      \State \textbf{if} $o_j$ has left its region \textbf{then} $\mathcal{P} \gets \mathcal{P} \setminus \{o_j\}$
    \EndFor
  \Until{verification (\ref{eq:verify}) succeeds} \Comment{attempt}
  \State $\mathcal{P} \gets \mathcal{P} \cup \{o_m\}$; store its crop in $\mathcal{M}$
  \State append the outcome to $\mathcal{H}$
\EndWhile
\end{algorithmic}
\end{algorithm}

Retries complete a reset only if the system knows when an attempt has failed.
Failures occur at different moments: the fingers close on the wrong object, the object lands off center, or a later step knocks a placed object out of its region.
The earlier a failure is caught, the less it wastes, but early checks run often and cannot query the MLLM, so \method checks at three levels, which are listed in \cref{alg:reset}.

\paragraph{Action-level grasp monitoring.}
Both the target switch in \cref{eq:bon} and the end of an attempt depend on whether the gripper holds an object.
We declare it holding at step $t$ when it has been commanded closed for at least $n_{\min}$ steps and the finger gap $w_t$ satisfies all of the following:
\begin{equation}
    w_t \geq w_{\min}, \quad
    w_0 - w_t \geq \delta_w, \quad
    |w_t - w_{t-\kappa}| < \varepsilon_w ,
    \label{eq:hold}
\end{equation}
where $w_0$ is the gap before the close command: the fingers are not fully closed, have moved inward and have stopped, which means that an object blocks them.
If they stop nearer another point of $\mathcal{X}_t$ than $\mathbf{x}_o$, the attempt is aborted and the gripper opens before the wrong object is lifted.
If the gripper reopens empty, the MLLM locates the target again, since the failed grasp may have nudged the object away.

\paragraph{Attempt-level verification.}
An attempt ends when the gripper has held an object and then stayed open for a few steps, or when it is aborted.
The robot then returns to its home pose, which gives the next attempt a start pose seen in training and the main camera an unobstructed view.
The MLLM acts as an off-the-shelf success detector~\cite{du2023vision}: it relocates the target, giving $\hat{\mathbf{x}}_o$, and the step is complete when:
\begin{equation}
    h \;\wedge\; \textit{open} \;\wedge\; \big\| \hat{\mathbf{x}}_{o,xy} - \mathbf{c}_{xy} \big\|_2 \leq r,
    \label{eq:verify}
\end{equation}
where $h$ indicates that the gripper held an object during the attempt and $\textit{open}$ that it ended open.
The radius $r$ is set below the tolerance $\tau$ of \cref{eq:restored}, so that the localization error of the MLLM does not accept an object outside its region.
An uncertain answer counts as not complete, and after three attempts on an object the reset goes to a human.

\paragraph{Scene-level memory and repair.}
Resetting several objects in sequence adds two failures that a single step cannot see: the MLLM may point at an object that is already in place but matches the description, and a later step may knock a placed object out of its region.
\method keeps a scene memory $\mathcal{M}$ that stores, for every object in $\mathcal{P}$, its point and a crop of the main image taken right after placement.
If the target point lies within $r$ of a placed object, the MLLM is shown zoomed crops of the points in $\mathcal{X}_t$ away from $\mathcal{P}$ and asked which one matches the description.
After every attempt, it also compares the stored crop of each placed object with the current crop at the same location, and an object that has left its region is removed from $\mathcal{P}$ and selected again like any unplaced object.
Only an explicit answer from the MLLM removes an object, because a false alarm would start a repair that can itself disturb the rest of the scene.

\begin{table*}[t]
\centering
\caption{\textbf{Block scenes of Sisyphus-Bench.} \method completes all five scenes zero-shot. SR: first-attempt success rate (\%); Time: wall-clock time per reset (s); Interv.: resets that needed a human. For all scenes, we adopt zero-shot (ZS) inference, \ie, the method uses no demonstrations from the test scenes. MP Skill, HALTER and \method query the same MLLM. Best in \textbf{bold}.}
\label{tab:main}
\setlength{\tabcolsep}{3pt}
\resizebox{\textwidth}{!}{%
\begin{tabular}{lc ccc ccc ccc ccc ccc ccc}
\toprule
& & \multicolumn{3}{c}{Side-by-Side} & \multicolumn{3}{c}{Twin-Tower} & \multicolumn{3}{c}{Three-Pillars} & \multicolumn{3}{c}{Bridge} & \multicolumn{3}{c}{Totem} & \multicolumn{3}{c}{Average} \\
\cmidrule(lr){3-5} \cmidrule(lr){6-8} \cmidrule(lr){9-11} \cmidrule(lr){12-14} \cmidrule(lr){15-17} \cmidrule(lr){18-20}
Methods & ZS & SR $\uparrow$ & Time $\downarrow$ & Interv. $\downarrow$ & SR $\uparrow$ & Time $\downarrow$ & Interv. $\downarrow$ & SR $\uparrow$ & Time $\downarrow$ & Interv. $\downarrow$ & SR $\uparrow$ & Time $\downarrow$ & Interv. $\downarrow$ & SR $\uparrow$ & Time $\downarrow$ & Interv. $\downarrow$ & SR $\uparrow$ & Time $\downarrow$ & Interv. $\downarrow$ \\
\midrule
AutoEval~\cite{zhou2025autoeval} & $\times$
    & 0.0 & 236.6 & 25.0 & 0.0 & 209.0 & 25.0 & 0.0 & 174.5 & 25.0
    & 0.0 & 252.3 & 25.0 & 0.0 & 212.1 & 25.0 & 0.0 & 216.9 & 25.0 \\
MP Skill~\cite{jiang2026rollout} & $\checkmark$
    & 12.0 & 93.3 & 22.0 & 0.0 & 104.0 & 25.0 & 0.0 & 86.2 & 25.0
    & 0.0 & 66.8 & 25.0 & 0.0 & 111.5 & 25.0 & 2.4 & 92.4 & 24.4 \\
HALTER~\cite{} & $\checkmark$
    & 0.0 & 85.2 & 25.0 & 0.0 & 109.6 & 25.0 & 0.0 & 218.2 & 25.0
    & 0.0 & 117.2 & 25.0 & 0.0 & 121.4 & 25.0 & 0.0 & 130.3 & 25.0 \\
\midrule
\rowcolor{oursrow}
\textbf{\method (ours)} & \checkmark & \textbf{80.0} & 189.8 & 5.0 & \textbf{84.0} & 200.0 & 4.0 & \textbf{88.0} & 163.6 & 3.0 & \textbf{92.0} & 170.9 & 2.0 & \textbf{80.0} & 184.6 & 4.0 & \textbf{84.8} & 181.8 & 3.6 \\
\bottomrule
\end{tabular}%
}
\end{table*}

\section{Experiments}
\label{sec:exp}

We evaluate \method on a physical robot.
\Cref{sec:exp_main} asks whether it resets held-out scenes and unseen objects with fewer attempts and interventions than existing reset systems, and \cref{sec:exp_ablation} which of the components in \cref{sec:method} these gains depend on, including the choice of MLLM.
A long run of consecutive resets with no human present, which tests unattended operation directly, is reported in the Appendix.

\subsection{Benchmark and Setup}
\label{sec:exp_setup}

\paragraph{Sisyphus-Bench.}
To our knowledge, object reset has no public benchmark, so we build Sisyphus-Bench on a real robot, since a reset only matters where a human would otherwise perform it.
It has five block scenes, each named after the structure a trial builds (\textit{Side-by-Side}, \textit{Twin-Tower}, \textit{Three-Pillars}, \textit{Bridge} and \textit{Totem}), in which three blocks must each return to their own colored region; all five scenes are illustrated in the Appendix.
Two extraction cases pull an object out before placing it in a preset region: a white test tube from its rack and a USB stick from a hub.
The post-training data of \vla are collected per motion type in the same workspace, with attribute-described instructions: P\&P is demonstrated only with blocks, and extraction only with an HDMI connector.
None of the five block structures or their layouts appear in these data, and neither the USB stick nor the test tube is ever extracted, so the extraction cases test whether a motion transfers across objects.
Every method runs 25 resets per block scene and per extraction case, except AutoEval, which we do not run on the extraction cases because it completes no block-scene reset even with demonstrations from every scene.
The ablations in \cref{sec:exp_ablation} use smaller subsets of the block-scene resets, so the absolute numbers of their full model differ slightly from those in Table~\ref{tab:main}.

\paragraph{Metrics.}
\label{sec:metric}
We report three common measures~\cite{jiang2026rollout}: the first-pass \emph{success rate} (SR), the share of resets in which every object is placed on its first attempt; the \emph{cycle time} (Time), the mean wall-clock time per reset; and the \emph{interventions} (Interv.), the number of resets that need a human.
None of them measures what retries cost: SR ignores retries, and cycle time mixes the number of attempts with the speed of the robot and the MLLM.
We therefore propose \emph{Tries-to-Reset} (\metric), the number of attempts per object:
\begin{equation}
    \text{\metric} = \frac{1}{M} \sum_{i=1}^{M} \frac{n_i}{K_i},
    \label{eq:metric}
\end{equation}
averaged over $M$ resets, where $K_i$ is the number of displaced objects in reset $i$ and $n_i$ its number of attempts $n^\star$ (\cref{eq:nstar}).
We cap attempts at three per object and charge a reset that needs a human the full cap, $n_i = 3K_i$, so a method cannot lower its \metric by failing.
\metric therefore ranges from 1, when every object is placed on its first attempt, to 3, when every reset needs a human to finish it.

\paragraph{Baselines and implementation.}
We compare with a learned reset policy, AutoEval~\cite{zhou2025autoeval}; a motion-planning executor, MP Skill; and an LLM-based reset framework, HALTER~\cite{jiang2026rollout}, which we reimplemented because its code is not released.
MP Skill~\cite{jiang2026rollout} replaces \vla inside \method with the GraspNet and cuRobo executor described in HALTER, so that the comparison isolates the executor.
Like the agent harnesses of \cref{sec:intro}, it needs no robot demonstrations, whereas \textbf{AutoEval is trained on demonstrations in our test scene} and HALTER on demonstrations of each of its atomic skills.
For a fair comparison, HALTER and MP Skill use the same MLLM as \method, GPT-6.1 Sol, in place of the Qwen3.5-397B of the original HALTER.
All methods share the goal specification, the attempt cap and the robot: a 6-DoF YAM arm with a parallel gripper, a fixed RGB-D camera above the table and a wrist camera.
More training details of each method and the evaluation protocol of Sisyphus-Bench are given in the Appendix.

\begin{table}[t!]
\centering
\caption{\textbf{How each block-scene reset is completed,} summed over the five scenes. A reset whose first pass fails is retried until it succeeds or reaches the cap of three attempts per object, after which a human completes it. \metric (\cref{eq:metric}) charges a human-completed reset three attempts per object; per-scene \metric is in the Appendix.}
\label{tab:retry}
\small
\setlength{\tabcolsep}{5pt}
\resizebox{\columnwidth}{!}{%
\begin{tabular}{l c ccc c}
\toprule
& & \multicolumn{3}{c}{Completed by} & \\
\cmidrule(lr){3-5}
Methods & Resets & First pass $\uparrow$ & Retry $\uparrow$ & Human $\downarrow$ & \metric $\downarrow$ \\
\midrule
AutoEval~\cite{zhou2025autoeval} & 125 & 0 & 0 & 125 & 3.00 \\
MP Skill~\cite{jiang2026rollout} & 125 & 3 & 0 & 122 & 2.95 \\
HALTER~\cite{jiang2026rollout} & 125 & 0 & 0 & 125 & 3.00 \\
\rowcolor{oursrow}
\textbf{\method (ours)} & 125 & \textbf{106} & \textbf{1} & \textbf{18} & \textbf{1.29} \\
\bottomrule
\end{tabular}%
}
\end{table}

\begin{figure*}[t]
\centering
\includegraphics[width=0.9\linewidth]{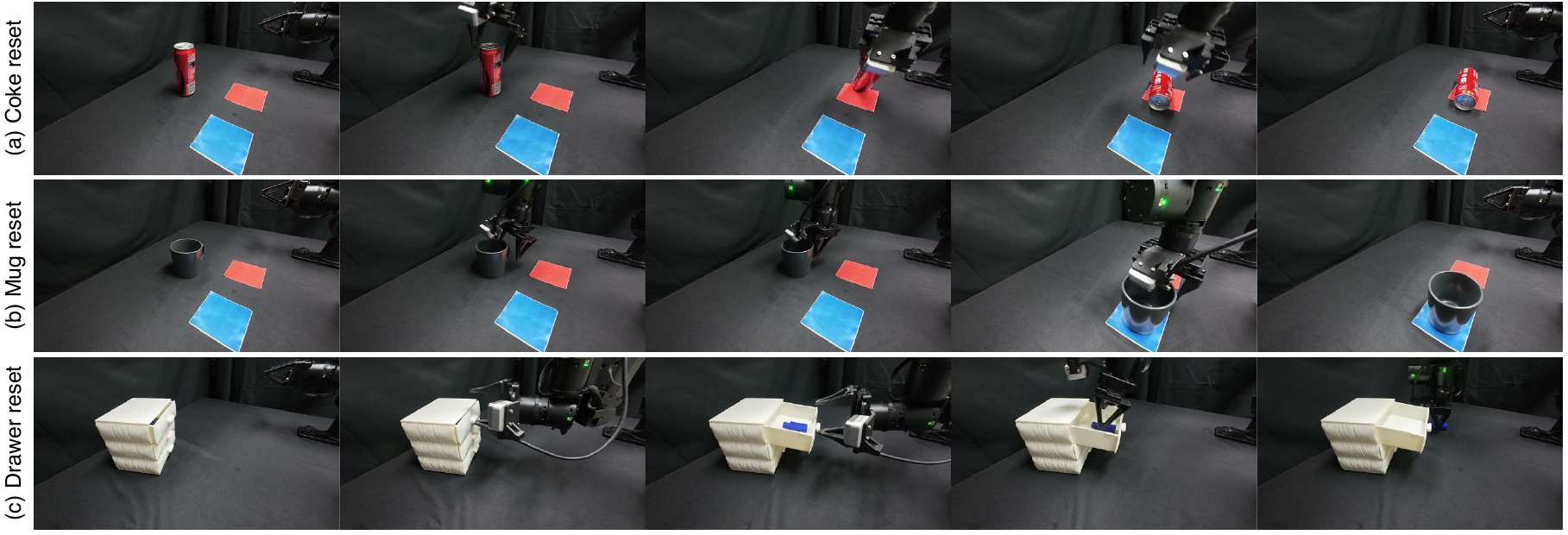}
\caption{\textbf{\method resets objects that \vla has never seen,} each row following one reset from left to right. Every row starts from the scene that a trial has left behind, and \method returns the object to its initial place. \vla learns P\&P from block scenes only, yet follows attribute-level MLLM instructions to return (a) a soda can to the red region and (b) a mug to the blue region without any further training. (c) For an object that a trial has put into a drawer, the robot pulls the drawer open and takes the object out.}
\label{fig:demo}
\end{figure*}

\subsection{Main Results}
\label{sec:exp_main}

\paragraph{Quantitative results on block scenes.}
\method resets 84.8\% of the block scenes on the first pass, against at most 2.4\% for the baselines, as Table~\ref{tab:main} shows.
When the first pass fails and the reset is retried, the baselines almost never finish without a human, so their \metric in Table~\ref{tab:retry} stays between 2.95 and the maximum of 3.00, while \method needs 1.29 attempts per object.
MP Skill differs from \method only in the executor, as it shares the MLLM, the goal specification and the closed loop, so this gap lies in how a decision is turned into motion.
\method also uses no demonstration from these scenes, whereas AutoEval is trained on every one of them and HALTER on demonstrations of each skill.
Retries complete 1 of the 19 resets whose first pass fails, and the other 18 are handed to a human, at most 5 per scene.
A reset takes \method 181.8\,s, longer than MP Skill and HALTER, whose resets mostly stop early for a human.

\begin{table}[ht]
\centering
\caption{\textbf{Extraction cases of Sisyphus-Bench.} A USB stick is pulled out of a hub and a test tube out of its rack. \vla has extracted neither object in training. SR (\%), Time (s), Interv.\ and \metric as in Tables~\ref{tab:main} and~\ref{tab:retry}. Best results in \textbf{bold}.}
\label{tab:challenging}
\small
\setlength{\tabcolsep}{3pt}
\resizebox{\columnwidth}{!}{%
\begin{tabular}{l cccc cccc}
\toprule
& \multicolumn{4}{c}{USB stick} & \multicolumn{4}{c}{Test tube} \\
\cmidrule(lr){2-5} \cmidrule(lr){6-9}
Methods & SR $\uparrow$ & Time $\downarrow$ & Interv. $\downarrow$ & \metric $\downarrow$ & SR $\uparrow$ & Time $\downarrow$ & Interv. $\downarrow$ & \metric $\downarrow$ \\
\midrule
MP Skill~\cite{jiang2026rollout} & 0.0 & 140.7 & 22 & 2.88 & 40.0 & 85.9 & 15 & 2.20 \\
HALTER~\cite{jiang2026rollout} & 0.0 & 167.3 & 22 & 3.00 & 32.0 & 115.7 & 8 & 2.12 \\
\rowcolor{oursrow}
\textbf{\method} & \textbf{92.0} & \textbf{71.8} & \textbf{0} & \textbf{1.16} & \textbf{100.0} & \textbf{70.0} & \textbf{0} & \textbf{1.00} \\
\bottomrule
\end{tabular}%
}
\end{table}

\paragraph{Quantitative results on extraction cases.}
On the two extraction cases of Table~\ref{tab:challenging}, \method succeeds on the first pass in 92.0\% of the USB resets and in every test-tube reset, and needs no intervention in either case.
MP Skill and HALTER never pull out the USB stick on the first pass and need a human in 22 of 25 resets; on the test tube they reach 40.0\% and 32.0\%, with 15 and 8 interventions.
Their \metric is therefore 2.12 or above, against 1.16 and 1.00 for \method.
Unlike on the block scenes, \method is also the fastest method here, at 71.8\,s and 70.0\,s per reset against 85.9\,s or more for the baselines.
Both objects are named by attributes, and \vla has extracted only an HDMI connector in training, so its extraction is not tied to the training object.

\paragraph{Generalization to unseen objects.}
We further evaluate \method on five real everyday objects whose categories are absent from the training data of \vla: a rice ball, a mug, a soft-pack drink, a packaged bread and a soda can.
For each object, we run five resets in which it is displaced together with two other objects, so every reset has three objects to place, under the goal specification and attempt cap of the block scenes.
The MLLM names every object only by a color and a shape that \vla has grounded on blocks, such as ``blue triangle'' for the rice ball and ``red cylinder'' for the soda can.
As Table~\ref{tab:everyday} shows, \method completes 80.0\% of these resets on the first pass, \ie, with all three objects placed on their first attempt, at a \metric of 1.40, close to the 84.8\% and 1.29 it reaches on the block scenes, although \vla has never been trained on any of these objects; Fig.~\ref{fig:demo} shows typical rollouts.
The resets with the mug and the soft-pack drink all succeed on the first pass, whereas those with the packaged bread and the soda can account for four of the five failures, all of which end in an intervention.
P\&P learned from blocks thus transfers to everyday objects of other materials without further training.

\begin{table}[t]
\centering
\caption{\textbf{Generalization to unseen everyday objects.} Each row covers five resets, in each of which the listed object is displaced together with two other objects. Described as: the color and shape by which the MLLM names the object to \vla in place of its category. SR (\%), Interv.\ and \metric as in Tables~\ref{tab:main} and~\ref{tab:retry}. The last row repeats the block-scene result from Table~\ref{tab:main}.}
\label{tab:everyday}
\small
\setlength{\tabcolsep}{4pt}
\begin{tabularx}{\columnwidth}{@{\hspace{4pt}}l l *{3}{>{\centering\arraybackslash}X}@{\hspace{4pt}}}
\toprule
Object & Described as & SR $\uparrow$ & \mbox{Interv. $\downarrow$} & \metric $\downarrow$ \\
\midrule
Mug & blue $+$ cylinder & 100.0 & 0 & 1.00 \\
Soft-pack drink & purple $+$ bar & 100.0 & 0 & 1.00 \\
Rice ball & blue $+$ triangle & 80.0 & 1 & 1.40 \\
Packaged bread & blue $+$ bar & 60.0 & 2 & 1.80 \\
Soda can & red $+$ cylinder & 60.0 & 2 & 1.80 \\
\midrule
\rowcolor{oursrow}
\textcolor{gray}{Block scenes} & & \textcolor{gray}{84.8} & \textcolor{gray}{18} & \textcolor{gray}{1.29} \\
\textbf{Everyday objects} & & \textbf{80.0} & \textbf{5} & \textbf{1.40} \\
\bottomrule
\end{tabularx}
\end{table}

\subsection{Ablation Study}
\label{sec:exp_ablation}

\begin{table}[ht]
    \centering
    \caption{\textbf{Ablation of semantic decoupling} on the block scenes, over 15 resets. MLLM: whether an MLLM selects and grounds each object. Instruction: how objects are named to the VLA.}
    \label{tab:abl_semantic}
    \small
    \setlength{\tabcolsep}{4pt}
    \resizebox{\columnwidth}{!}{%
    \begin{tabular}{l c c ccc}
    \toprule
    Variant & MLLM & Instruction & SR $\uparrow$ & Interv. $\downarrow$ & \metric $\downarrow$ \\
    \midrule
    VLA only & $\times$ & task-level & 0.0 & 15 & 3.00 \\
    + MLLM & \checkmark & category & 6.7 & 14 & 2.87 \\
    \rowcolor{oursrow}
    + attributes (\textbf{\method}) & \checkmark & attribute & \textbf{86.7} & \textbf{2} & \textbf{1.27} \\
    \bottomrule
    \end{tabular}%
    }
\end{table}

\paragraph{Effect of semantic decoupling.}
Table~\ref{tab:abl_semantic} separates the two choices behind \vla on the block scenes: whether an MLLM decomposes the reset, and whether objects are named to the VLA by category or by attributes.
Without the MLLM, a VLA that receives the whole reset as one task-level instruction completes none of the 15 resets.
Adding the MLLM but keeping category names, with a $\pi_{0.5}$ post-trained on category instructions, completes only one, at an SR of 6.7\% and a \metric of 2.87.
Replacing the category names with attributes raises SR to 86.7\% and lowers \metric to 1.27, and 2 resets need a human instead of 14.
The gain thus comes mainly from naming objects by their attributes rather than from adding the MLLM alone.

\begin{table}[ht]
    \centering
    \caption{\textbf{Ablation of the initial-noise search} on the block scenes. All rows run the same frozen \vla and differ only in how the executed chunk is sampled and chosen. Samples: candidates drawn per query; Scale: the scale of the initial noise; Selection: the rule that picks the executed candidate. Best in \textbf{bold}.}
    \label{tab:abl_noise}
    \small
    \setlength{\tabcolsep}{4pt}
    \resizebox{\columnwidth}{!}{%
    \begin{tabular}{l c c c ccc}
    \toprule
    Variant & Samples & Scale & Selection & SR $\uparrow$ & Interv. $\downarrow$ & \metric $\downarrow$ \\
    Single sample & 1 & 1 & -- & 81.1 & 11 & 1.33 \\
    Single sample, scaled & 1 & $\sigma$ & -- & 82.2 & 8 & 1.31 \\
    BoN-5 & 5 & 1 & endpoint & 84.4 & \textbf{7} & 1.24 \\
    \midrule
    \rowcolor{oursrow}
    \textbf{\method} (BoN-5\&scaled) & 5 & $\sigma$ & endpoint & \textbf{88.9} & \textbf{7} & \textbf{1.19} \\
    \bottomrule
    \end{tabular}%
    }
\end{table}

\paragraph{Effect of the initial-noise search.}
Table~\ref{tab:abl_noise} separates the two parts of the search: endpoint selection over several candidates and the noise scale $\sigma$.
With a single sample, scaling the noise raises SR from 81.1\% to 82.2\% and lowers \metric from 1.33 to 1.31 and the interventions from 11 to 8.
Drawing five candidates and executing the one whose endpoint is closest to the target matters more, raising SR to 84.4\% and lowering \metric to 1.24 even at $\sigma = 1$.
Combining both gives the best SR of 88.9\% and \metric of 1.19, so the gains add up.

\begin{table}[ht]
\centering
\caption{\textbf{Ablation of the closed-loop recovery} on the block scenes, over 15 resets. Each row disables one level of \cref{sec:recovery}: wrong-grasp abort (Action), MLLM verification (Attempt) or scene memory (Scene). Unaided: resets with no human (\%).}
\label{tab:abl_recovery}
\small
\setlength{\tabcolsep}{4pt}
\resizebox{\columnwidth}{!}{%
\begin{tabular}{l ccc ccc}
\toprule
Variant & Action & Attempt & Scene & Unaided $\uparrow$ & Interv. $\downarrow$ & \metric $\downarrow$ \\
\midrule
w/o wrong-grasp abort & $\times$ & \checkmark & \checkmark & 33.3 & 10 & 2.38 \\
w/o MLLM verification & \checkmark & $\times$ & \checkmark & 46.7 & 8 & 2.18 \\
w/o scene memory & \checkmark & \checkmark & $\times$ & 33.3 & 10 & 2.36 \\
\rowcolor{oursrow}
Full loop (\textbf{\method}) & \checkmark & \checkmark & \checkmark & \textbf{86.7} & \textbf{2} & \textbf{1.27} \\
\bottomrule
\end{tabular}%
}
\end{table}

\paragraph{Effect of the closed-loop recovery.}
Table~\ref{tab:abl_recovery} disables one level of the closed loop at a time on the block scenes.
Since every level acts only after an attempt has gone wrong, we compare the variants by how many resets they finish without a human rather than by first-pass SR.
Without the abort, the gripper lifts whatever it has closed on; without the verification, an attempt is complete once an object is released, wherever it lands; and without the scene memory, placed objects are neither protected nor rechecked.
Each removal lowers the unaided share from 86.7\% to at most 46.7\% and raises \metric from 1.27 to at least 2.18, as 8 to 10 of the 15 resets then need a human instead of 2.
No level is therefore covered by the other two levels of the closed loop.

\begin{table}[ht]
\centering
\caption{\textbf{\method with different MLLMs} on the block scenes, over 25 resets, with \vla and all other settings fixed. SR (\%), Time (s), Interv.\ and \metric as in Tables~\ref{tab:main} and~\ref{tab:retry}. $\Delta$: change of GPT-5.6 Sol relative to the default GPT-6.1 Sol.}
\label{tab:mllm}
\small
\setlength{\tabcolsep}{4pt}
\begin{tabularx}{\columnwidth}{@{\hspace{4pt}}l *{4}{>{\centering\arraybackslash}X}@{\hspace{4pt}}}
\toprule
MLLM & SR $\uparrow$ & Time $\downarrow$ & \mbox{Interv. $\downarrow$} & \metric $\downarrow$ \\
\midrule
\rowcolor{oursrow}
GPT-6.1 Sol (default) & \textbf{88.0} & \textbf{174.9} & \textbf{3} & \textbf{1.24} \\
GPT-5.6 Sol & 28.0 & 305.5 & 13 & 2.16 \\
\midrule
\quad $\Delta$ & \textcolor{gray}{$-$60.0} & \textcolor{gray}{$+$130.6} & \textcolor{gray}{$+$10} & \textcolor{gray}{$+$0.92} \\
\bottomrule
\end{tabularx}
\end{table}

\vspace{-10pt}
\paragraph{Choice of MLLM.}

The MLLM selects, grounds and verifies every attempt, so it bounds the reliability of \method.
As Table~\ref{tab:mllm} shows, replacing GPT-6.1 Sol with GPT-5.6 Sol lowers SR from 88.0\% to 28.0\% and raises \metric from 1.24 to 2.16, while the resets that need a human grow from 3 to 13 and the cycle time from 174.9\,s to 305.5\,s.
The gap comes from the MLLM alone, which can be upgraded without retraining the policy.
Scene difficulty, failure causes and the MLLM cost are analyzed in the Appendix.

\section{Conclusion}
\label{sec:conclusion}

We presented \method, a task-agnostic object reset framework built on the observation that reset is dominated by pick-and-place, where an object's category decides which object to move but not how.
An MLLM thus describes each object by attributes, and \vla moves it from them alone.
On Sisyphus-Bench, \method resets five held-out block scenes with 1.29 attempts per object and transfers P\&P and extraction to unseen objects.

{
    \small
    \bibliographystyle{ieeenat_fullname}
    \bibliography{main}
}

\clearpage
\maketitlesupplementary

\renewcommand{\thesection}{\Alph{section}}
\renewcommand{\thetable}{\Roman{table}}
\renewcommand{\thefigure}{\Roman{figure}}
\setcounter{section}{0}
\setcounter{table}{0}
\setcounter{figure}{0}
\renewcommand{\theequation}{\Roman{equation}}
\setcounter{equation}{0}
\renewcommand{\theHsection}{supp.\Alph{section}}
\renewcommand{\theHtable}{supp.\Roman{table}}
\renewcommand{\theHfigure}{supp.\Roman{figure}}
\renewcommand{\theHequation}{supp.\Roman{equation}}

\begingroup
\parfillskip=0pt plus .47\linewidth\relax

\noindent Sections~\ref{sec:bench} and~\ref{sec:protocol} define the benchmark scenes, reset criteria, and evaluation protocol. Sections~\ref{sec:data}--\ref{sec:ablation} describe the Outis-VLA training data, the reset controller, the baselines, and the ablations. Section~\ref{sec:analysis} examines when resets fail, how often retries recover them, and how much time the MLLM adds. Section~\ref{sec:longrun} reports consecutive resets on Twin-Tower and measures how often downstream policy evaluation requires a human to reset the scene.

\section{Sisyphus-Bench}
\label{sec:bench}

\paragraph{Block scenes.}
Each block scene is named after the structure that a trial builds
from three blocks, as shown in Fig.~\ref{fig:scenes}. The five scenes use five
blocks in total, listed in Table~\ref{tab:sceneblocks}. A reset starts from the built structure and is complete when each of
the three blocks rests in a colored region of its own. Let
$\mathbf{x}_k$ be the position of object $o_k$ in the table plane and
$\mathbf{c}_1,\dots,\mathbf{c}_K$ the centers of the $K$ target
regions. The scene state $s=(\mathbf{x}_1,\dots,\mathbf{x}_K)$ is valid
when every object rests, within a tolerance $\tau$, in a region of its
own,
\begin{equation}
  \rho(s)=\max_{\phi}\prod\nolimits_{k}
  \mathbf{1}\bigl[\lVert\mathbf{x}_k-\mathbf{c}_{\phi(k)}\rVert_2\le\tau
  \,\wedge\,\mathrm{rest}(o_k)\bigr],
  \label{eq:valid}
\end{equation}
where $\phi$ ranges over one-to-one assignments of objects to regions
and $\mathrm{rest}(o_k)$ indicates that $o_k$ is at rest on the table.
We use $\tau = 3$\,cm. None of the
five structures or their layouts appears in the training data of
Outis-VLA; the individual blocks do, as described in Section~\ref{sec:data}.

\begin{figure*}[t]
  \centering
  \includegraphics[width=\linewidth]{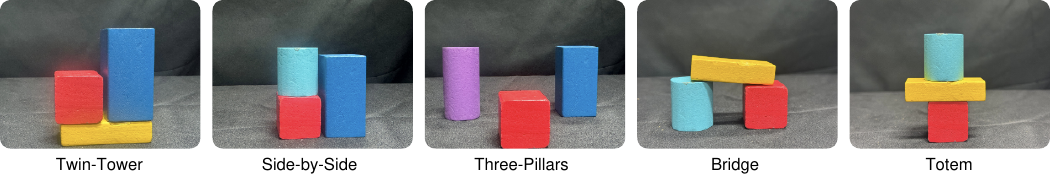}
\caption{\textbf{The five block scenes of Sisyphus-Bench.} Before each reset, an operator assembles the three blocks listed in Table~\ref{tab:sceneblocks} into the pictured structure. A reset succeeds when each block rests within 3\,cm of the center of a distinct target region. Outis-VLA sees the individual blocks during training and encounters these structures only at evaluation.}
  \label{fig:scenes}
\end{figure*}

\begin{table}[!ht]
  \centering
  \caption{\textbf{Blocks in each block scene.}}
  \label{tab:sceneblocks}
  \small
  \begin{tabular}{@{}ll@{}}
    \toprule
    Scene & Blocks \\
    \midrule
    Side-by-Side  & red cube, blue bar, blue cylinder \\
    Twin-Tower    & red cube, blue bar, yellow bar \\
    Three-Pillars & red cube, blue bar, purple cylinder \\
    Bridge        & red cube, yellow bar, blue cylinder \\
    Totem         & red cube, yellow bar, blue cylinder \\
    \bottomrule
  \end{tabular}
\end{table}

\paragraph{Extraction cases.}
In the USB case, a USB stick plugged into a hub is pulled out and placed in a target region; in the test-tube case, a white test tube is taken out of its rack and placed in a target region. For both fixtures, we apply the same criterion for successful placement as in the block scenes in Eq.~\eqref{eq:valid}.

\paragraph{Everyday objects.}
Five objects whose categories do not appear in the training data of
Outis-VLA are used: a rice ball, a mug, a soft-pack drink, a packaged
bread and a soda can. No human writes their descriptions: after the
MLLM locates the object, it is shown a $96{\times}96$ crop around the
located pixel, upsampled to $384{\times}384$, and picks one color and
one shape from $V_\text{attr}$, defined in Section~\ref{sec:impl}; the chosen words
fill the instruction template. Each object is reset five times, each time displaced together with two other
objects, so every reset has three objects to place.

\section{Evaluation protocol}
\label{sec:protocol}

Every episode starts from a scene of the kind a trial leaves behind.
A human builds the structure of Fig.~\ref{fig:scenes} by hand before
every reset, so all methods start from the same five scenes.
Every method runs 25 resets on each of the five block scenes and on each of
the two extraction cases, except AutoEval, which is not run on the
extraction cases.
A reset runs until the method reports it complete or reaches the cap
of three attempts per object. A human intervenes when the robot
cannot continue on its own: the cap is reached, an object leaves the
workspace or the reach of the arm, the hardware fails, the arm fails
the home-pose check after an attempt, an attempt crashes, the human
has to move the arm home by hand, or the system asks for help because
an MLLM query cannot be answered. Each case counts as one intervention; Table~\ref{tab:intervention_causes}
breaks the interventions of the block scenes down by cause. After every episode, a human
checks the final scene against Equation~\eqref{eq:valid}; a scene that the
method reports complete but that violates it counts as a failed reset
with one intervention.

Retries are measured by Tries-to-Reset (TTR), the number of attempts
per object,
\begin{equation}
  \mathrm{TTR}=\frac{1}{M}\sum_{i=1}^{M}\frac{n_i}{K_i},
  \label{eq:ttr}
\end{equation}
averaged over $M$ resets, where $K_i$ is the number of displaced
objects in reset $i$ and $n_i$ its number of attempts. A reset that
needs a human is charged the full cap, $n_i = 3K_i$, so TTR ranges from
1, when every object is placed on its first attempt, to 3, when every
reset needs a human.

The clock starts when the reset starts and stops when the method ends it: it reports every object placed, an object reaches the cap, or it asks for help. The time a human then spends completing the reset is not counted. Each run waits once for an operator to confirm the start, and this wait lies inside the timed span.
For every attempt we log the human label and the verdict of the MLLM, whether a human intervened, how the attempt ended, the selected candidate of every action chunk with its score, and every MLLM call with its type, latency and answer, as summarized in Table~\ref{tab:logs}. These records link the final scene outcome to the plan and motions that produced it.

\begin{table}[t]
  \centering
  \caption{\textbf{Logged data of each reset.}}
  \label{tab:logs}
  \small
  \begin{tabular}{@{}lp{0.62\linewidth}@{}}
    \toprule
    File & Contents \\
    \midrule
    labels & per attempt: human and MLLM verdicts, manual homing,
             intervention; per reset: final success, attempts,
             interventions, final object positions \\
    MLLM log & one line per call: type, attempt, latency, error, answer \\
    attempt log & per chunk: candidate scores, selection reason,
                  inference latency, stop reason \\
    target & coarse and refined pixels of object and region \\
    execution & joint and tool-tip trajectories, grasp and home checks \\
    video & top and wrist cameras \\
    \bottomrule
  \end{tabular}
\end{table}

\section{Training data and Outis-VLA}
\label{sec:data}

\paragraph{Data.}
All demonstrations are collected by teleoperation in the same
workspace at 30\,Hz, with instructions written only in the closed
vocabulary defined in Section~\ref{sec:impl}.
The block P\&P demonstrations cover 30 combinations of block and region
(10 blocks $\times$ 3 regions).
The extraction demonstrations use HDMI connectors. Neither the USB stick nor the test tube appears in an extraction demonstration during training. For the drawer example in Section~\ref{sec:analysis}, we train a separate checkpoint with 50 additional episodes of opening a drawer and removing an object. Table~\ref{tab:data} summarizes the two training stages for the benchmark checkpoint and excludes the additional drawer episodes.
 Table~\ref{tab:testblocks} lists the episodes of the five
blocks used in the test scenes, summed over the three target
regions. Fig.~\ref{fig:datavis} shows examples.

\begin{table}[t]
  \centering
  \caption{\textbf{Training data of Outis-VLA.} Unique episodes;
  the merged stage-2 set contains 2{,}574 entries before deduplication.}
  \label{tab:data}
  \small
  \begin{tabular}{@{}lrr@{}}
    \toprule
    & Stage 1 & Stage 2 \\
    \midrule
    Block P\&P  & 1{,}372 & 1{,}642 \\
    HDMI connector   &      81 &     133 \\
    \midrule
    Total       & 1{,}453 & 1{,}775 \\
    Instructions & 34 & 34 \\
    \bottomrule
  \end{tabular}
\end{table}

\begin{table}[t]
  \centering
  \caption{\textbf{P\&P episodes of the five blocks used in the test
  scenes}, summed over the three target regions.}
  \label{tab:testblocks}
  \small
  \begin{tabular}{@{}lrr@{}}
    \toprule
    Block & Stage 1 & Stage 2 \\
    \midrule
    red cube        & 221 & 221 \\
    blue bar        & 206 & 296 \\
    purple cylinder & 226 & 271 \\
    blue cylinder   &  89 & 133 \\
    yellow bar      &  92 &  92 \\
    \midrule
    Total           & 834 & 1{,}013 \\
    \bottomrule
  \end{tabular}
\end{table}

\begin{figure}[t]
  \centering
  \includegraphics[width=\linewidth]{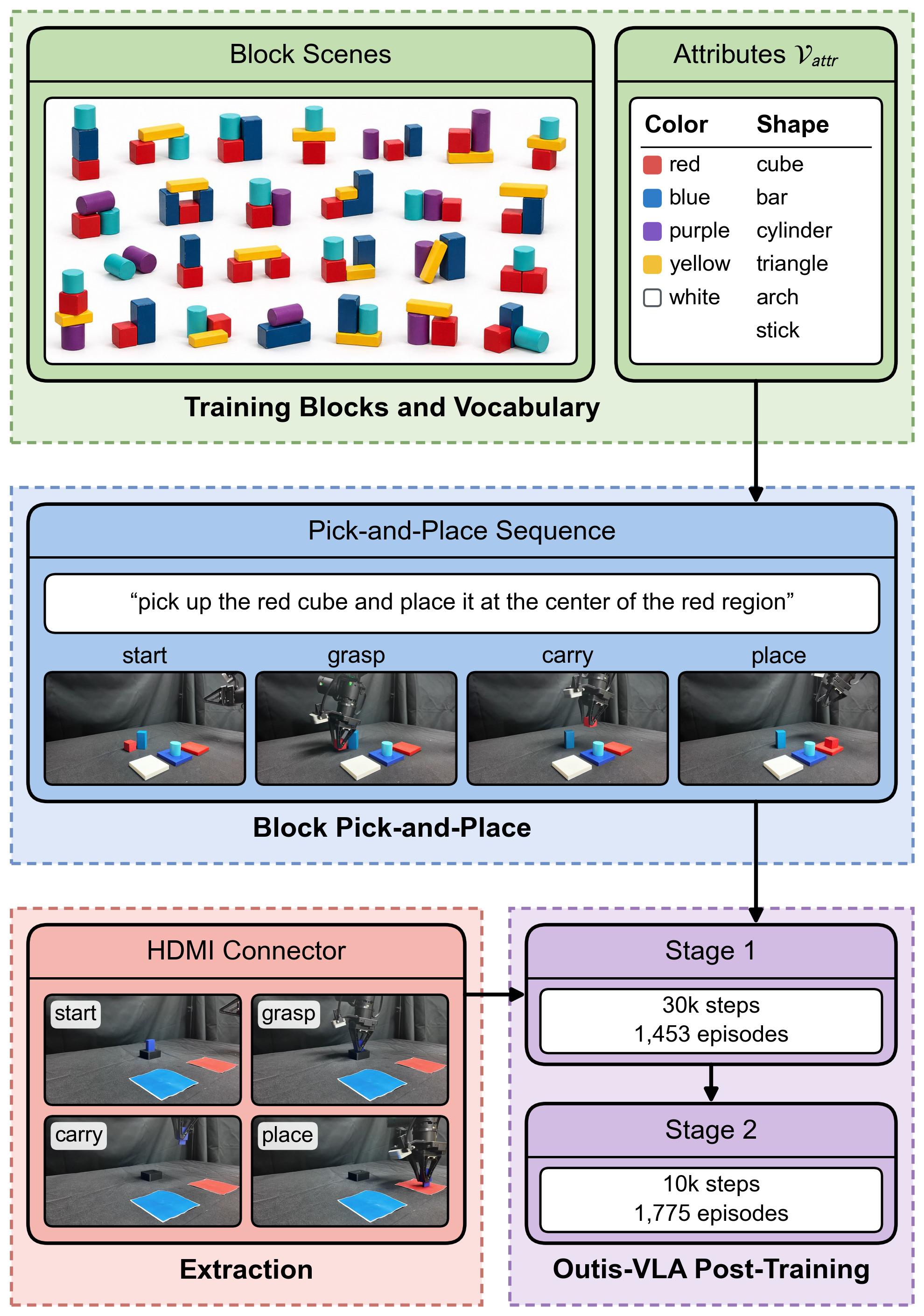}
  \caption{\textbf{Training data of Outis-VLA.}
  Top: the training blocks and the attribute vocabulary
  $V_\text{attr}$ of colors and shapes.
  Middle: a block pick-and-place sequence with its instruction.
  Bottom: extraction of an HDMI connector, and the two post-training
  stages with their steps and unique episodes, as listed in Tables~\ref{tab:data} and \ref{tab:train}.}
  \label{fig:datavis}
\end{figure}

\paragraph{Training.}
We retain the architecture and action space of $\pi_{0.5}$ and update all parameters in both stages. Starting from the base checkpoint, we train for 30{,}000 steps on the stage-1 data and continue for 10{,}000 steps on the stage-2 data. Table~\ref{tab:train} lists the optimization and inference settings.
\begin{table}[t]
  \centering
  \caption{\textbf{Training and inference settings of Outis-VLA.}}
  \label{tab:train}
  \small
  \begin{tabular}{@{}lp{0.58\linewidth}@{}}
    \toprule
    Item & Value \\
    \midrule
    Initialization & $\pi_{0.5}$ base for stage 1; the stage-1 checkpoint for stage 2 \\
    Training steps & 30k (stage 1) + 10k (stage 2) \\
    Batch size & 8 \\
    Optimizer & AdamW, learning rate $2.5\times10^{-5}$, $\beta=(0.9,0.95)$, weight decay 0.01, gradient clipping at 1.0 \\
    Schedule & 1{,}000 warm-up steps in stage 1 and 500 in stage 2, cosine decay to $2.5\times10^{-6}$ \\
    Precision & bfloat16; no parameter-efficient tuning \\
    Images & top and wrist RGB, $640\times480$ resized to $224\times224$ \\
    Proprioception & 6 joint angles and the gripper state \\
    Action chunk & $H=50$, of which the first 10 steps are executed \\
    Normalization & quantile for state and action \\
    Euler steps & 10 \\
    Control rate & 30\,Hz \\
    Inference & one RTX 5090 on the robot PC \\
    \bottomrule
  \end{tabular}
\end{table}

\section{Implementation of Sisyphus}
\label{sec:impl}

\paragraph{Hyperparameters.}
Sisyphus uses one set of hyperparameters in all scenes and cases, listed in Table~\ref{tab:hparams}. The finger gap $w$ is normalized to $(0,1)$. The following equations specify how the controller uses these thresholds during execution.

\paragraph{Target point.}
A pixel $\mathbf{u}$ that the MLLM returns on the top image is lifted
to the world frame with the calibrated camera model and the depth map
$D$,
\begin{equation}
  \mathbf{x}=\operatorname*{median}_{\mathbf{u}'\in\mathcal{W}(\mathbf{u})}
  \Pi^{-1}\bigl(\mathbf{u}',D(\mathbf{u}')\bigr),
  \label{eq:supp_lift}
\end{equation}
where $\Pi^{-1}$ back-projects a pixel at its depth and
$\mathcal{W}(\mathbf{u})$ is a small window around $\mathbf{u}$. Applied
to the pixel of the object and to that of the region, it gives the
object point $\mathbf{x}_o$ and the region center $\mathbf{c}$; applied
to every object that the MLLM enumerates, it gives the point set
$\mathcal{X}_t$.

\paragraph{Initial-noise search.}
Outis-VLA maps an initial noise to an action chunk,
\begin{equation}
  \mathbf{A}_t=\Phi_\theta\bigl(\boldsymbol{\epsilon};\,O_t,\ell\bigr),
  \qquad \boldsymbol{\epsilon}\sim\mathcal{N}(\mathbf{0},\mathbf{I}),
  \label{eq:supp_policy}
\end{equation}
where $O_t$ is the observation, $\ell$ the instruction and
$\mathbf{A}_t=(\mathbf{a}_{t,1},\dots,\mathbf{a}_{t,H})$. At each query,
BoN-$N$ draws $N$ noises $\boldsymbol{\epsilon}_i=\sigma\mathbf{z}_i$
with $\mathbf{z}_i\sim\mathcal{N}(\mathbf{0},\mathbf{I})$, denoises them
into candidate chunks $\mathbf{A}^{(i)}$, and executes the one whose
planned endpoint is closest to the target $\mathbf{g}$ in the table
plane,
\begin{align}
  \hat{\mathbf{p}}^{(i)} &= \mathbf{p}_t+\mathbf{s}\odot
  \sum\nolimits_{j=1}^{H}\Delta\mathbf{p}^{(i)}_{t,j},
  \label{eq:supp_endpoint}\\
  i^\star &= \arg\min_i\,
  \bigl\lVert\hat{\mathbf{p}}^{(i)}_{xy}-\mathbf{g}_{xy}\bigr\rVert_2,
  \label{eq:select}
\end{align}
where $\mathbf{p}_t$ is the current end-effector position,
$\Delta\mathbf{p}^{(i)}_{t,j}$ the translation of step $j$ of candidate
$i$, and $\mathbf{s}$ converts normalized actions into meters. The
target is $\mathbf{g}=\mathbf{x}_o$ before the grasp and
$\mathbf{g}=\mathbf{c}$ while the object is held. The search is switched
off once the end effector is within $d_\text{near}$ of $\mathbf{g}$, and
after a grasp, the search resumes once the gripper has risen by $\Delta z$ from the grasp height.

\paragraph{Holding state.}
The gripper is declared holding at step $t$ when it has been commanded
closed for at least $n_\text{min}$ steps and the finger gap $w_t$
satisfies
\begin{equation}
  w_t\ge w_\text{min},\;\; w_0-w_t\ge\delta_w,\;\;
  \lvert w_t-w_{t-\kappa}\rvert<\varepsilon_w,
  \label{eq:holding}
\end{equation}
where $w_0$ is the gap before the close command: the fingers are not
fully closed, have moved inward and have stopped.

\paragraph{Verification.}
After an attempt, the MLLM locates the target again, which gives
$\hat{\mathbf{x}}_o$, and the step is complete when
\begin{equation}
  h\,\wedge\,\mathit{open}\,\wedge\,
  \bigl\lVert\hat{\mathbf{x}}_{o,xy}-\mathbf{c}_{xy}\bigr\rVert_2\le r,
  \label{eq:supp_verify}
\end{equation}
where $h$ indicates that the gripper held an object during the attempt
and $\mathit{open}$ that it ended open. The acceptance radius $r$ is set below the tolerance $\tau$ of Eq.~\eqref{eq:valid}, leaving a margin for localization error near the acceptance boundary.

\begin{table}[t]
  \centering
  \caption{\textbf{Hyperparameters of Sisyphus}, in the notation of
  Eq.~\eqref{eq:valid} and \eqref{eq:supp_lift}--\eqref{eq:holding}, with distances measured in the robot workspace.}
  \label{tab:hparams}
  \small
  \setlength{\tabcolsep}{4pt}
  \begin{tabular}{@{}llp{0.52\linewidth}@{}}
    \toprule
    Symbol & Value & Role \\
    \midrule
    $N$ & 5 & candidates per chunk \\
    $\sigma$ & 0.5 & scale of the initial noise \\
    $d_\text{near}$ & 6\,cm & search off within this of $\mathbf g$ \\
    $\Delta z$ & 3\,cm & rise before the search resumes \\
    $n_\text{min}$ & 5 steps & closed steps before holding \\
    $w_\text{min}$ & 0.12 & smallest gap counted as holding \\
    $\delta_w$ & 0.15 & smallest inward motion \\
    $\kappa$ & 3 steps & lag of the stopped test \\
    $\varepsilon_w$ & 0.001 & bound of the stopped test \\
    $\tau$ & 3\,cm & tolerance of Equation~\eqref{eq:valid} \\
    $\mathcal{W}(u)$ & $7{\times}7$\,px & depth median window of Equation~\eqref{eq:supp_lift} \\
    -- & $96{\times}96$\,px, $4\times$ & refinement crop around $u_0$ \\
    -- & 60\,s & time limit of an attempt \\
    -- & 10 steps & open steps that end an attempt \\
    -- & 6\,cm & home-pose check tolerance \\
    -- & 3 per object & attempt cap \\
    \bottomrule
  \end{tabular}
\end{table}

\paragraph{Vocabulary and instructions.}
$V_\text{attr}$ contains five colors (red, blue, purple, yellow,
white) and six shapes (cube, bar, cylinder, triangle, arch, stick).
The MLLM picks one color and one shape for the target and adds a position
phrase, such as \emph{on the left}, when two objects in the scene share
both attributes. Section~3.2 of the main paper gives the instruction template used by the policy.

\paragraph{Prompts.}
The MLLM is queried with five prompts: planning (which object goes
to which free region), localization of the object and the regions,
refinement on the upsampled crop, attribute translation, and
verification. The full prompts are released with the code.

\paragraph{Closed loop.}
Fig.~\ref{fig:loop} draws Algorithm 1 of the main paper as a flow
chart. The three levels act at different rates and catch different
failures. The action level runs at every chunk, from proprioception
only, and catches a grasp on the wrong object before the object is
lifted. The attempt level runs once per attempt and asks the MLLM
whether the object rests in its region; it catches a missed grasp, a
drop and an off-center release. The scene level runs after every
attempt and catches an object that an earlier step had placed and a
later step displaced.

\begin{figure}[t]
\centering
\includegraphics[width=\linewidth]{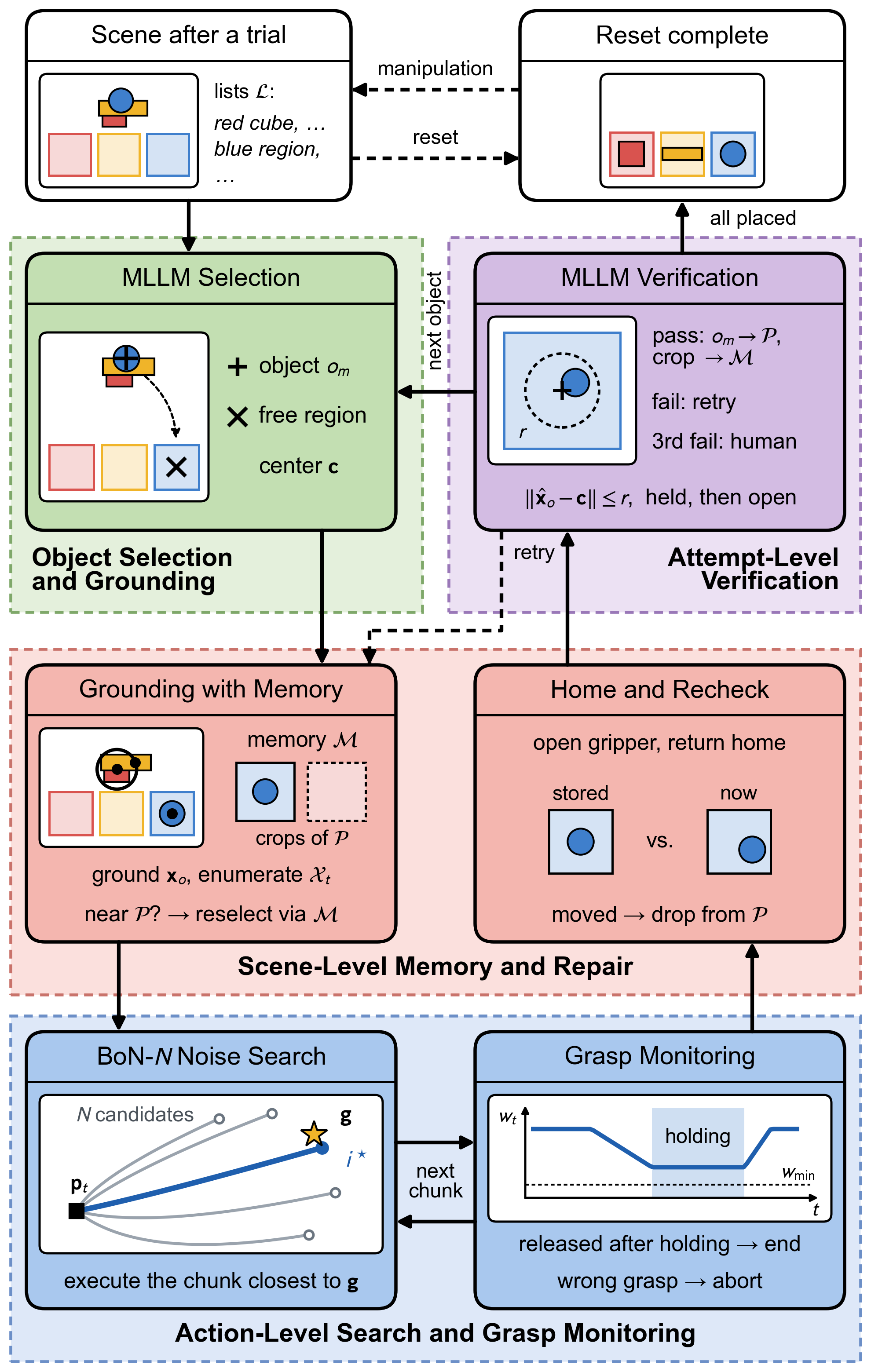}
\caption{\textbf{The hierarchical closed loop of Algorithm 1.} The three nested loops run per object, per attempt and per action chunk. Colored nodes identify the checks that trigger recovery at each level.}
\label{fig:loop}
\end{figure}

\section{Baselines}
\label{sec:baselines}

\paragraph{AutoEval.}
AutoEval~\cite{zhou2025autoeval} pairs a learned reset policy with a
learned success classifier. Its reset policy is OpenVLA-7B fine-tuned
with LoRA (rank 8, learning rate $5\times10^{-4}$, effective batch 16,
5{,}000 steps) as a single model for all tasks, on 250 demonstrations collected in the five test scenes;
frames are subsampled by 3 (10\,Hz) and resized to $224\times224$.
The success classifier is PaliGemma-3B fine-tuned with LoRA (rank 8)
for 1{,}500 steps on 816 labeled top-camera frames (379 positive, 437
negative); it reaches 98.0\% accuracy on 198 held-out frames. These
frames come from runs in the five test scenes. Each object has a time
budget of 100\,s.

\paragraph{MP Skill.}
MP Skill~\cite{jiang2026rollout} replaces Outis-VLA inside Sisyphus with the GraspNet and cuRobo
executor described in HALTER: GraspNet proposes a grasp at the object located by the MLLM, and
cuRobo plans a trajectory to it and on to the target region. Everything else is shared with
Sisyphus, namely the MLLM, the goal specification, the attempt cap and the closed loop, so the
comparison isolates the executor. MP Skill needs no robot demonstrations. Within an attempt it
executes the planned trajectory without re-observation; the MLLM then verifies the outcome. A failed check triggers a new attempt under the same retry rule as Sisyphus.

\paragraph{HALTER.}
HALTER~\cite{jiang2026rollout} is evaluated as a full system, which we reimplemented from the
paper because its code is not released. It uses GPT-6.1 Sol, the MLLM of Sisyphus, in place of
the Qwen3.5-397B of the original. Its planner builds a scene graph with GroundedSAM and uses the
MLLM to score, plan and verify. It has one atomic skill, pick-and-place of an object to a
region. A plan has at most three skills, and a skill is verified on the scene graph rebuilt
after it. After a failed skill, HALTER captures a new image, rebuilds the scene graph and
retries the same skill, up to three attempts per object as for the other methods; the original plan remains in effect throughout these retries. 

\section{Protocols of the ablations}
\label{sec:ablation}

The ablations of semantic decoupling in Table~6 of the main paper and of the
closed loop in Table~8 of the main paper run 5 resets on each of
Side-by-Side, Bridge and Totem, 15 per variant. In the category-instruction
variant of Table~6, $\pi_{0.5}$ is post-trained on the same demonstrations
with instructions that name each object by its category and its start
position.

\section{Further analysis}
\label{sec:analysis}

\paragraph{Scene difficulty.}
All block scenes displace three objects, so we compare them by
structure, as shown in Table~\ref{tab:perscene} and Fig.~\ref{fig:outcomes}.
The TTR of Sisyphus stays between 1.16 and 1.40: Bridge is the
easiest, with 23 of 25 resets completed on the first pass, and
Side-by-Side and Totem are the hardest, with 20 of 25. The baselines
do not separate the scenes, as their TTR is at or within 0.24 of the
maximum score of 3 across all five block scenes.

\begin{table}[t]
  \centering
  \caption{\textbf{Per-scene TTR on the block scenes.} Best in bold.}
  \label{tab:perscene}
  \small
  \setlength{\tabcolsep}{4pt}
  \begin{tabular}{@{}lcccccc@{}}
    \toprule
    Method & Side. & Twin. & Three. & Bridge & Totem & Avg. \\
    \midrule
    AutoEval & 3.00 & 3.00 & 3.00 & 3.00 & 3.00 & 3.00 \\
    MP Skill & 2.76 & 3.00 & 3.00 & 3.00 & 3.00 & 2.95 \\
    HALTER   & 3.00 & 3.00 & 3.00 & 3.00 & 3.00 & 3.00 \\
    Sisyphus (ours) & \textbf{1.40} & \textbf{1.32} & \textbf{1.24} & \textbf{1.16} & \textbf{1.35} & \textbf{1.29} \\
    \bottomrule
  \end{tabular}
\end{table}

\begin{figure}[t]
  \centering
  \includegraphics[width=\linewidth]{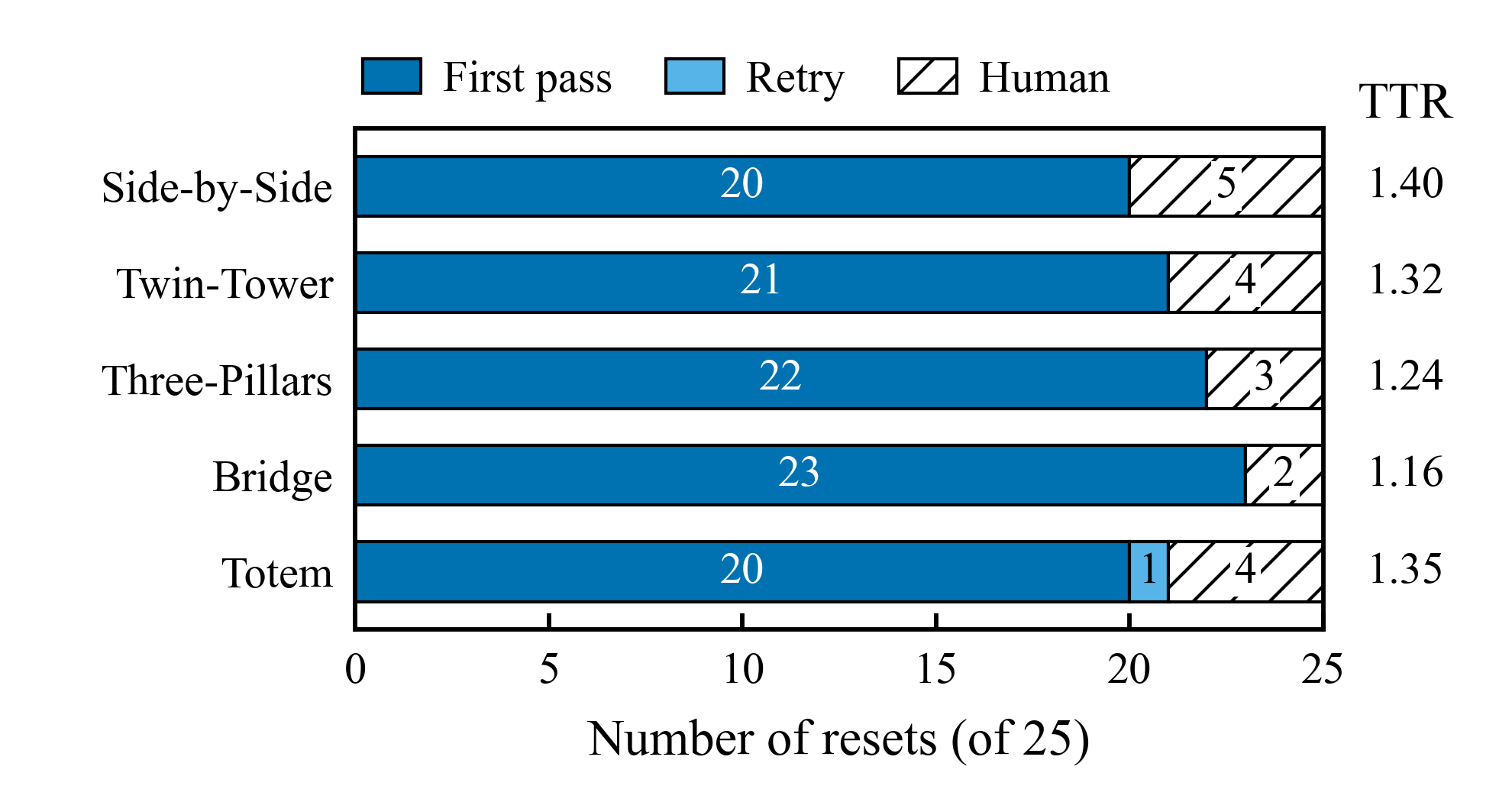}
  \caption{\textbf{Outcomes of Sisyphus resets in each block
  scene}: on the first pass, after a retry, or by a human, as defined
  in Section~\ref{sec:protocol}. Each scene contributes 25 resets to the comparison.}
  \label{fig:outcomes}
\end{figure}

\paragraph{How many attempts a reset needs.}
An average can hide a long tail of resets that need many attempts.
We therefore plot Reset@$k$, the share of resets completed without a
human when each object is allowed at most $k$ attempts, as shown in Fig.~\ref{fig:resetk}. On the block scenes, Sisyphus completes
84.8\% of the resets at $k=1$ and 85.6\% at $k=3$, so its low TTR
comes from first-pass success rather than from retries. On the USB
stick it rises from 92\% to 100\%, while MP Skill and HALTER reach
12\%; on the test tube, HALTER rises from 32\% to 68\% but stays below
the 100\% that Sisyphus reaches on the first pass.

\begin{figure}[t]
  \centering
  \includegraphics[width=\linewidth]{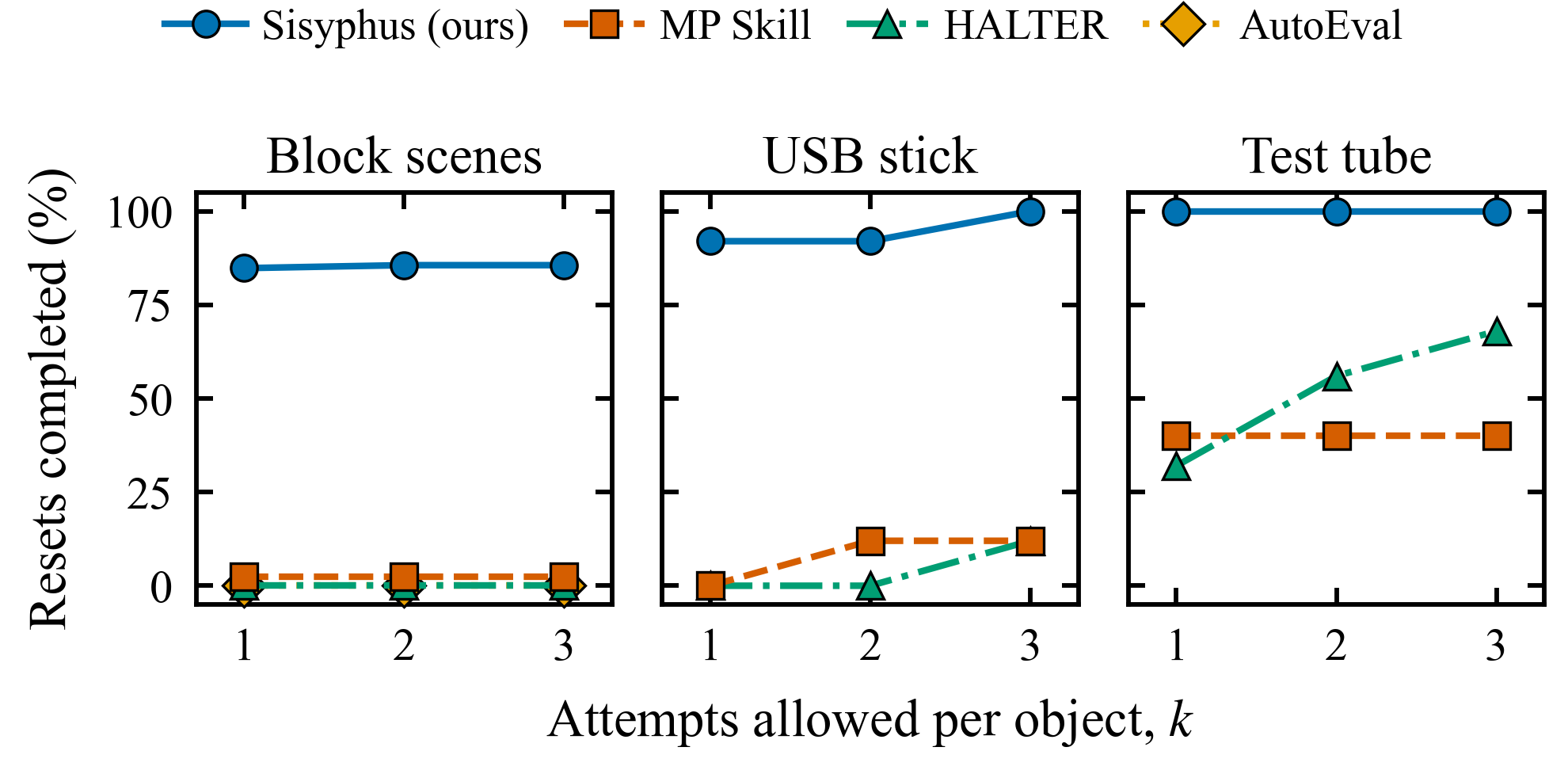}
  \caption{\textbf{Reset@$k$}: resets completed without a human when each object is allowed at most $k$ attempts. On the block scenes, the curves of HALTER and AutoEval coincide at zero.}
  \label{fig:resetk}
\end{figure}

\paragraph{Where failed attempts come from.}
Fig.~\ref{fig:attempt_outcomes} splits the 390 attempts of the 125
block-scene resets by the human label, and the failed ones by how the
system ended them. Of the 24 failed attempts, 16 ran out of time,
because the object was not grasped or the policy stopped moving, and 8
released the object outside its region or dropped it. They concentrate
on Side-by-Side (13) and Totem (9); the other three scenes have 2 in
total. The MLLM verification rejected 22 of the 24 failed attempts and
1 of the 366 successful ones.

\begin{figure}[t]
  \centering
  \includegraphics[width=\linewidth]{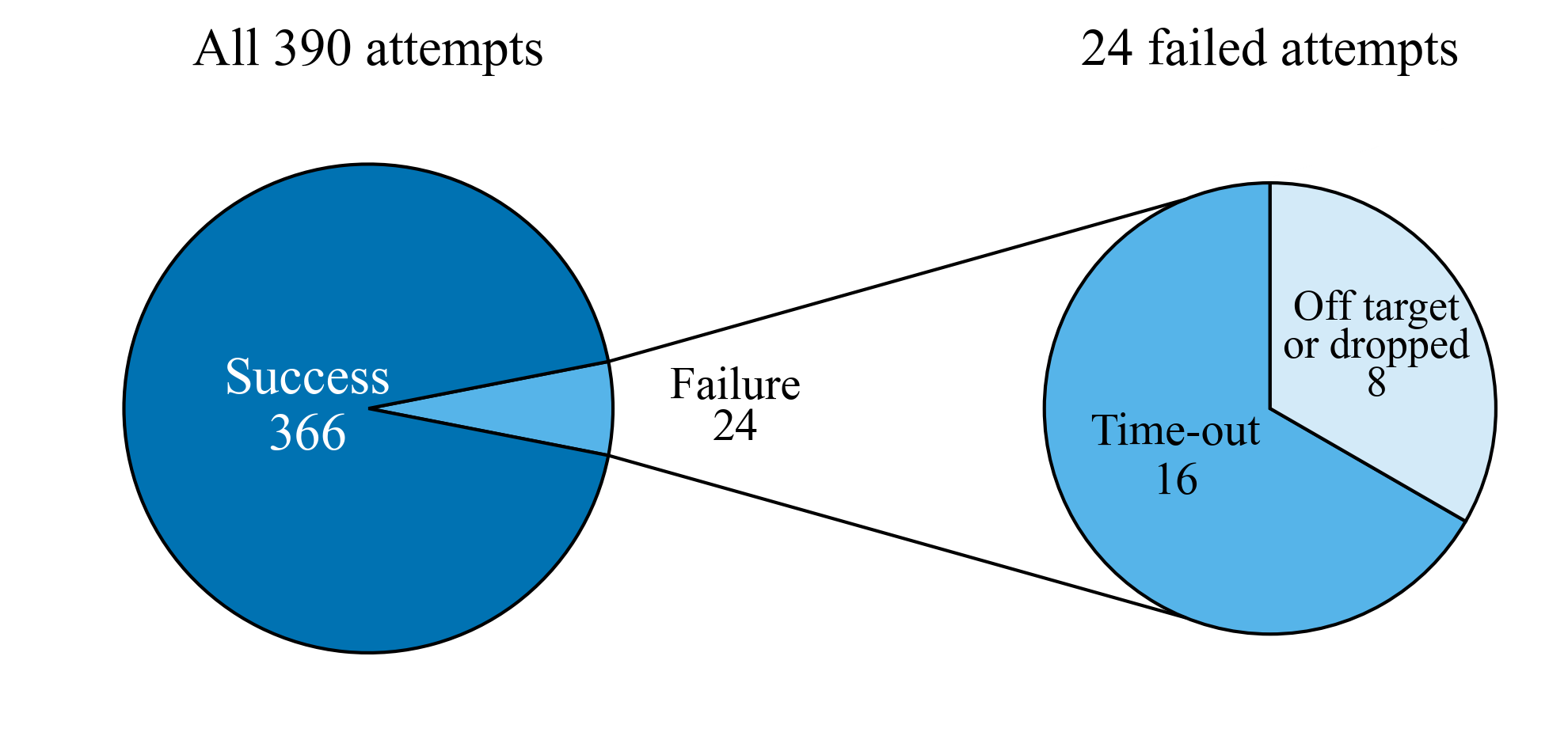}
  \caption{\textbf{How the attempts of Sisyphus end}, over the 390 attempts of the 125 block-scene resets, by human label. Right: how the system ended the 24 failed attempts. Of the 366 successful attempts, 2 reached the time limit despite successful placement.}
  \label{fig:attempt_outcomes}
\end{figure}

\begin{table*}[t]
  \centering
  \caption{\textbf{Planning errors of GPT-5.6 Sol}, from the logged plans.
  Each row lists the objects in the order the MLLM selected them; the
  boldface identifies the object selected at the step documented in the reasoning excerpt.}
  \label{tab:plancases}
  \small
  \setlength{\tabcolsep}{5pt}
  \begin{tabular}{@{}lp{2.4cm}p{4.8cm}p{5.0cm}l@{}}
    \toprule
    Scene & Error & Selected objects & Reasoning (excerpt) & Outcome \\
    \midrule
    Bridge & \raggedright covered block &
      \raggedright \textbf{blue cylinder} (under the yellow bar) &
      \raggedright ``the blue cylinder is visible and can be placed into the empty blue region'' &
      reset failed \\
    Bridge & \raggedright covered block after a failed grasp &
      \raggedright yellow bar (failed), \textbf{blue cylinder} (bar still on top) &
      \raggedright ``the blue cylinder is visibly exposed beside the overlapping bar and cube'' &
      reset failed \\
    Totem & \raggedright covered block &
      \raggedright \textbf{yellow bar} (under the blue cylinder), red cube, blue cylinder (dropped), blue cylinder &
      \raggedright ``The yellow bar is unobstructed on top of the object cluster'' &
      1 intervention \\
    Side-by-Side & \raggedright confuses two blue objects &
      \raggedright blue cylinder (to white, failed), \textbf{red cube}, blue cylinder, blue bar, blue bar, blue cylinder &
      \raggedright ``The blue bar is already in the white region'' (the blue bar had not been moved) &
      reset failed \\
    \bottomrule
  \end{tabular}
\end{table*}

\begin{figure}[t]
  \centering
  \includegraphics[width=0.85\linewidth]{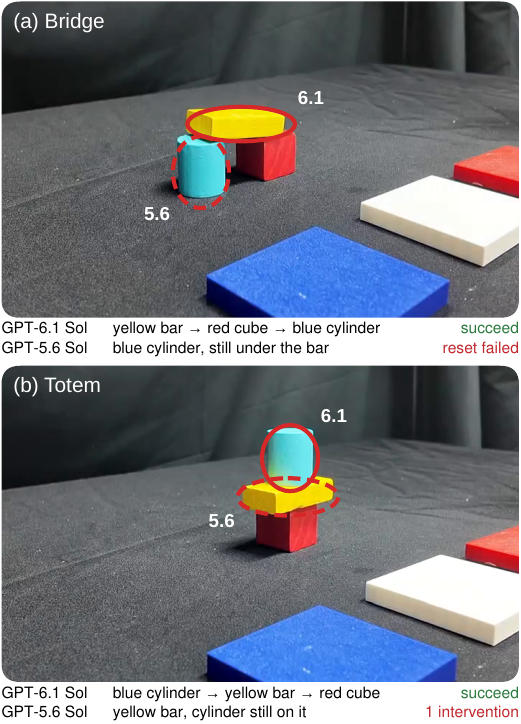}
  \caption{\textbf{Plans of the two MLLMs on the same scenes}, at the
  start of a reset (third-person camera). Solid: first object chosen by
  GPT-6.1 Sol, which takes the top block first. Dashed: first object
  chosen by GPT-5.6 Sol, a block that another block still covers.}
  \label{fig:plancases}
\end{figure}

\paragraph{Where interventions come from.}
A reset counts as an intervention in Table~3 of the main paper whenever a
person had to finish or touch it. Besides the case named in its caption, an
object reaching the attempt cap, this includes resets that \method reported
as complete but that failed the final human check, and resets in which a
person stepped in during the run for one of the other reasons listed in
Section~\ref{sec:protocol}. Table~\ref{tab:intervention_causes} lists the 18
interventions by cause. Half of them are resets that failed only the
final check. No reset needed a person because of a failed home-pose check, a
crash or an MLLM query that could not be answered.

\begin{table}[t]
  \centering
  \caption{\textbf{Causes of the 18 interventions} in the 125 block-scene
  resets of Tables~2 and~3 of the main paper, with the number of failed
  attempts recorded in each of the five scenes.}
  \label{tab:intervention_causes}
  \small
  \setlength{\tabcolsep}{4pt}
  \begin{tabular}{@{}lccccc@{}}
    \toprule
    Scene & Interv. & Cap & Final check & Other & Failed att. \\
    \midrule
    Side-by-Side  & 5  & 2 & 2 & 1 & 13 \\
    Twin-Tower    & 4  & 0 & 1 & 3 & 1  \\
    Three-Pillars & 3  & 0 & 3 & 0 & 0  \\
    Bridge        & 2  & 0 & 2 & 0 & 1  \\
    Totem         & 4  & 2 & 1 & 1 & 9  \\
    \midrule
    Total         & 18 & 4 & 9 & 5 & 24 \\
    \bottomrule
  \end{tabular}
\end{table}

\paragraph{Cost of the MLLM.}
A block-scene reset makes a median of 13 MLLM calls, which take a
median of 51.0\,s, 30\% of its median wall-clock time of 166.8\,s
(125 resets; wall-clock time runs from the start of the reset to its
last log entry). An extraction reset makes
5 calls and spends a similar share, 26--28\%. The median latency of a call lies between 2.8\,s and 4.2\,s for every type, as listed in Table~\ref{tab:calls}, so the cost
grows with the number of objects and of retries.

\begin{table}[t]
  \centering
  \caption{\textbf{Latency of MLLM calls} by type, over all logged
  resets.}
  \label{tab:calls}
  \small
  \begin{tabular}{@{}lrrr@{}}
    \toprule
    Call & Calls & Median (s) & Mean (s) \\
    \midrule
    Planning      & 1{,}550 & 3.6 & 4.0 \\
    Localization  & 1{,}228 & 4.2 & 4.7 \\
    Refinement    & 1{,}203 & 3.7 & 4.0 \\
    Verification  & 1{,}017 & 3.8 & 4.5 \\
    Attributes    &     323 & 2.8 & 3.3 \\
    \bottomrule
  \end{tabular}
\end{table}

\paragraph{Planning examples.}
We compare the logged plans of GPT-6.1 Sol and GPT-5.6 Sol on
Side-by-Side, Bridge and Totem, three of the block scenes of the MLLM comparison in
Table~9 of the main paper. GPT-6.1 Sol names the stacking relation in
its reasoning and unstacks from the top. In all five Totem resets it
moves the blue cylinder, then the yellow bar, then the red cube
(``The blue cylinder is on top of the stacked objects''), and in all
five Bridge resets it moves the yellow bar first (``The yellow bar
lies across the other objects \ldots\ to expose the red cube and blue
cylinder''); all ten resets succeed. GPT-5.6 Sol makes three kinds of
planning error, listed in Table~\ref{tab:plancases} and shown in
Fig.~\ref{fig:plancases}. It selects a block that another block still
covers; after a failed grasp it re-plans a covered block; and it
confuses the two blue objects of Side-by-Side, reporting the blue bar
as placed after the blue cylinder has landed in the white region.
Because these errors come from the plan rather than from the motion,
a retry that repeats the same plan cannot remove them.

\begin{figure}[t]
  \centering
  \includegraphics[width=\linewidth]{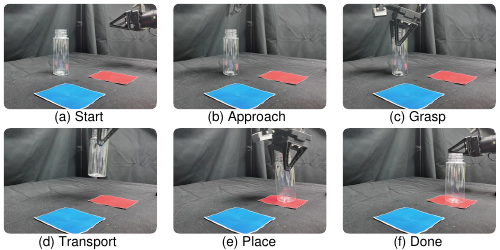}
  \caption{%
  Resetting a transparent plastic bottle, an object whose material
  does not appear in the training data of Outis-VLA. (a)~Start.
  (b)~Approach. (c)~Grasp. (d)~Transport. (e)~Placement in the red region.
  (f)~The arm has returned home and the bottle stands in the target region.
  Frames from a third-person camera.}
  \label{fig:transparent}
\end{figure}

\paragraph{Transparent object.}
Outis-VLA is trained only on opaque objects, and a transparent object is a
hard case for a learned visuomotor policy: its appearance comes mostly from
the background and the light behind it rather than from the object itself.
We place a transparent plastic bottle on the table and run \method without
any change to the method, the prompts or the policy.
As shown in \cref{fig:transparent}, \method grounds the bottle by its
attributes, grasps it, and leaves it standing upright in the red target region.
The MLLM describes the bottle as a ``white cylinder,'' using the same color and shape terms as in training. Outis-VLA grasps it and places it upright in the red region. A failed placement check would trigger another attempt, as in the block scenes. We did not quantify how transparency affects the depth estimates used for targeting and verification.

\paragraph{Drawer.}
Sisyphus-Bench covers two motion types, P\&P and extraction. Of the 150 tasks of
RoboTwin~2.0, RoboDojo and LIBERO, P\&P alone resets 78\%, adding extraction raises this share
to 85\%, and adding articulated objects raises it to 93\%. We therefore show one articulated
object qualitatively. A trial leaves a USB stick in a closed drawer, and the reset pulls the
drawer open and takes the USB stick out. As for the other motion types, the object is named
only by attributes from $V_{\text{attr}}$, and only the words of the motion and its fixture
are added to $V_{\text{act}}$. The policy for this case comes from a separate post-training
run, described in Section~\ref{sec:data}, and the case is not part of the TTR results.
\section{Unattended operation}
\label{sec:longrun}

\paragraph{Setup.}
We run Sisyphus for 25 consecutive resets of the Twin-Tower scene in one session of 2.0\,h.
Between rounds a person rebuilds the start layout, which takes the place of the trial that
would leave it; during a reset nobody touches the scene unless Sisyphus asks for help or stops.
Within a round, Sisyphus plans, executes, verifies and retries on its own. The session uses
the method and hyperparameters of Section~\ref{sec:impl} (BoN-5, $\sigma = 0.5$, at most three attempts per
object, wrong-grasp abort) on an RTX 5090 workstation. The robot operates on a black tabletop throughout the session.

\paragraph{Results.}
Sisyphus completes 22 of the 25 resets without help
(in Table~\ref{tab:longrun}): 18 resets need exactly one attempt per object and
4 more are recovered by retries (5--7 attempts). A person is first needed in
round 10, about 44\,min into the session. The three rounds that need a person
are two in which one object fails three attempts and Sisyphus asks for help,
and one in which the home check after an attempt fails and Sisyphus stops.
No round needs a person because of a wrong success report. A round takes
a median of 188\,s. The median time spent on MLLM calls is 83\,s per round.

\begin{table}[t]
  \centering
  \caption{\textbf{Continuous operation}: 25 consecutive Twin-Tower resets in one 2.0\,h
session. A person rebuilds the start layout between rounds; Sisyphus performs every reset.}
  \label{tab:longrun}
  \small
  \begin{tabular}{@{}lc@{}}
    \toprule
    Rounds & 25 \\
    Session length & 2.0\,h \\
    Reset without help & 22 / 25 (88\%) \\
    \quad one attempt per object & 18 \\
    \quad recovered by retries & 4 \\
    Rounds that needed a person & 3 \\
    \quad object failed three attempts & 2 \\
    \quad home check failed & 1 \\
    First round that needed a person & 10 \\
    Time per round, median & 188\,s \\
    MLLM time per round, median & 83\,s \\
    Attempts per round, mean & 3.6 \\
    \bottomrule
  \end{tabular}
\end{table}

\paragraph{Downstream policy evaluation.}
We evaluate the same $\pi_{0.5}$ policy on the instruction ``pick up the red cube and place it at the center of the white region.'' We alternate human and \method resets in blocks of five episodes, for 25 episodes per condition (as shown in Table~\ref{tab:downstream}). The policy succeeds in 21 of 25 episodes with \method resets and 17 of 25 with human resets (16 of 20 after the first human-reset block). Human resets require 14.7\,min of hands-on work across all 25 episodes. With \method, only one reset requires intervention. The reset procedure averages 87.8\,s, including 37.8\,s for MLLM calls (43\%). The measured reset interval averages 150\,s when it includes pre-flight checks, returning the arm home, and recording success labels.
\begin{table}[t]
  \centering
  \caption{\textbf{Downstream policy evaluation} of the same policy with human
  and with \method resets, 25 episodes each. Total time is the sum over all
  episodes of policy execution and reset, including evaluation bookkeeping;
  the \method reset itself takes 87.8\,s per reset (MLLM 37.8\,s).
  Interv.\ counts resets that needed a person.}
  \label{tab:downstream}
  \small
  \setlength{\tabcolsep}{4pt}
  \begin{tabular}{@{}lccc@{}}
    \toprule
    Reset by & Policy SR (\%) $\uparrow$ & Total time (min) $\downarrow$ & Interv. $\downarrow$ \\
    \midrule
    Human  & 68.0 & \textbf{36.2} & 25 \\
    \method (ours) & \textbf{84.0} & 84.2 & \textbf{1} \\
    \bottomrule
  \end{tabular}
\end{table}

\par\endgroup

\end{document}